\pdfoutput=1
\documentclass[12pt,letterpaper]{article}
\usepackage[round,authoryear]{natbib}
\usepackage[ruled,vlined]{algorithm2e}
\usepackage{amsmath,amssymb,amsthm,mathtools,xcolor,booktabs}
\usepackage{fullpage,setspace}
\usepackage{hyperref}
\usepackage{caption}
\usepackage{graphicx}

\newtheorem{theorem}{Theorem}
\newtheorem{proposition}{Proposition}

\theoremstyle{definition}

\theoremstyle{plain}

\newcommand{\bbE}{\mathbb E}
\newcommand{\bbP}{\mathbb P}
\newcommand{\bbR}{\mathbb R}
\newcommand{\calA}{\mathcal A}

\newcommand{\calC}{\mathcal C}

\newcommand{\wh}{\widehat}
\newcommand{\wt}{\widetilde}
\newcommand{\trans}{\mathsf T}
\newcommand{\ind}[1]{\mathbf 1\!\left\{#1\right\}}

\newcommand{\abs}[1]{\left\lvert #1\right\rvert}
\newcommand{\spn}{\operatorname{span}}

\newcommand{\argmin}{\operatorname*{argmin}}
\newcommand{\argmax}{\operatorname*{argmax}}
\newcommand{\Reg}{\operatorname{Reg}}

\title{\Large\bfseries Online Assortment Optimization with Exposure and Choice Effects}
\author{Shiwen Ye, Yuwen Wang*, Junhui Wang \\
  \small Department of Statistics and Data Science \\
  \small The Chinese University of Hong Kong, Shatin, N.T., Hong Kong SAR, China \\
  \footnotesize *Corresponding author \\
  \multicolumn{1}{@{}c@{}}{\footnotesize\textbf{Contact:} swye@link.cuhk.edu.hk (SY); wangyw@link.cuhk.edu.hk (YW); junhuiwang@cuhk.edu.hk (JW)}}
\date{}

\begin{document}
\onehalfspacing

\maketitle

\begin{abstract}
In online assortment selection, both displayed items and realized user choices can shape future preferences, whereas existing models typically capture at most one of these histories. We propose an exposure-choice dynamic multinomial logit (ECD-MNL) model that represents past displays and choices through linear recursions on item features coupled with parameter matrices within a fixed parameter dimension. We establish parameter identification, characterize average-reward optimality, and show that omitting either history can incur linear regret. For unknown preferences, we develop an epoch-based online learning and planning algorithm combining penalized maximum likelihood estimation, basis approximation of the average-reward bias function, and a dynamic programming subroutine that solves each linearized assortment problem in time linear in catalog size. We further establish planning error bounds and a high-probability regret bound with a sublinear estimation term. Simulations and an application to KuaiRand-1K demonstrate consistent reward gains over competing benchmarks, alongside improved choice prediction and opposing exposure and choice effects.
\end{abstract}

\doublespacing
\section{Introduction}\label{sec:introduction}

\begin{figure}[!htb]
  \centering
  \includegraphics[width=0.96\linewidth]{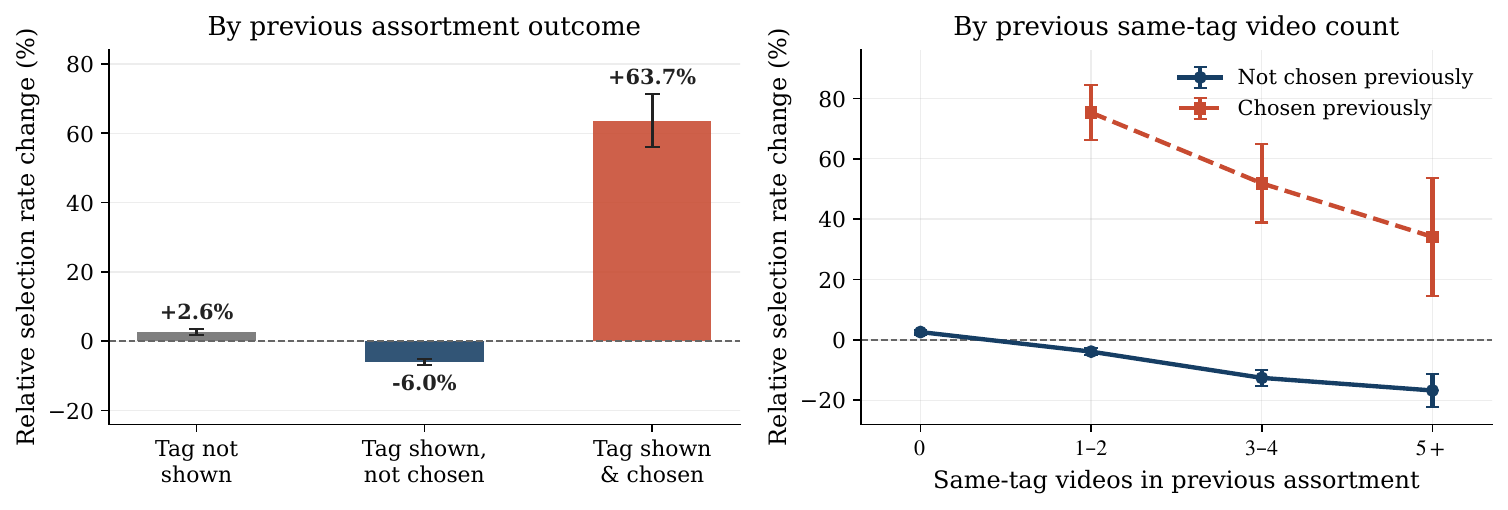}
  \caption{Relative change in video selection rate across $2{,}042{,}594$ tagged impressions from $318$ KuaiRand-1K users, by previous-assortment tag outcome on the left and further by previous same-tag count on the right. Deviations from each user's mean rate for the same tag and current tag count are divided by the $2.62\%$ overall selection rate, with user-clustered $95\%$ confidence intervals.}
  \label{fig:kuairand_stylized}
\end{figure}

Online platforms such as video streaming services and e-commerce marketplaces repeatedly decide which content or products to display to users in order to generate views, clicks, or purchases. At each interaction, the platform offers a small assortment of items from a large catalog, and the user either selects an item or chooses none. Across repeated interactions, user preferences may evolve in response to both what the platform displays and what the user chooses. For example, repeated impressions can induce boredom and exposure fatigue \citep{cao2019dynamic,chae2019wearout,rafieian2023adaptive} or build awareness and familiarity \citep{sahni2019experimental,todri2020tradeoffs} even when nothing is selected, whereas selecting and consuming an item can reinforce interest in related attributes \citep{guadagni1983,bronnenberg2012evolution} or trigger satiation and variety seeking \citep{baucells2010,caro2012product,song2019diversify}. Figure~\ref{fig:kuairand_stylized} illustrates both history effects in Kuaishou's video recommendation log \citep{gao2022kuairand}, detailed in Section~\ref{sec:real_data}. Relative to a user's baseline selection rate for videos carrying a given content tag, showing that tag in the previous assortment without selection lowers subsequent selection, whereas a prior selection sharply raises it; moreover, displaying more videos with that tag in the previous assortment steadily erodes subsequent selection under both outcomes. These opposing patterns suggest that an offered assortment can shape future demand through both the exposure accumulated across all displayed items and the preference shift triggered by the chosen item, motivating assortment policies that account for both effects to maximize long-run reward.

However, existing assortment and recommendation models capture only part of these dynamics. Standard multinomial logit (MNL) assortment models and bandits \citep{talluri2004,rusmevichientong2010dynamic,agrawal2019mnl,chen2020contextualassortment,kallus2020,lee2025confidence,lee2026lowrank} assume preferences are unaffected by past interactions, so observed choices are used only to estimate parameters and, absent inventory constraints, each period's full-information optimal assortment is myopic. Among history-dependent approaches, models of past displays \citep{braun2013online,he2026assortment} update preferences solely from offered items, treating chosen and unchosen items alike; models of past choices \citep{guadagni1983,lattin1987,ie2019slateq,song2019diversify,lee2025preference} update preferences only from the chosen item and ignore unchosen displays; and repeated-interaction MNL models with persistent random utilities \citep{wang2026assortment} condition on a single Gumbel draw per item rather than modeling evolving feature-level preferences. Meanwhile, temporal recommender models \citep{koren2009temporal,zhang2021dynamic} treat preference drift as exogenous rather than shaped by offered assortments, and bandit and reinforcement learning models with memory, satiation, or MNL transitions \citep{kleinberg2018recharging,warlop2018fighting,leqi2021rebounding,rafieian2023adaptive,clerici2024memory,park2025mnlrl} select a single action per period rather than an assortment.

In this paper, we propose an exposure-choice dynamic MNL (ECD-MNL) model and develop an online learning and planning framework for maximizing long-run average reward. Rather than tracking multi-period item histories or item-specific lags, ECD-MNL represents past displays and realized choices through low-dimensional linear recursions on item features coupled with parameter matrices, capturing flexible lag decay within a fixed state dimension while generalizing across large catalogs and new items. Over continuous feature states, our algorithm combines epoch-based penalized maximum likelihood estimation and item-level exploration bonuses with smooth basis approximation of the average-reward bias function. Our planning reduction exploits a basic asymmetry between the two histories, namely that choice is a stochastic single-item response entering only through the chosen item, whereas exposure is deterministic and additive across the displayed assortment and couples all offered items in the next-state bias. Linearizing the fitted bias with respect to the assortment's exposure increment separates future choice values inside the MNL fraction from unconditional display adjustments outside it, allowing each resulting assortment problem to be solved over a grid of total attraction weights via Lagrangian pruning and dynamic programming.

Our main contributions are threefold. First, we establish parameter identification for ECD-MNL and prove under known preferences that every parameter vector admits a constant optimal average reward and a Lipschitz continuous bias function on continuous states, whose variation across realized choices is bounded independently of exposure sensitivity when cumulative choice sensitivity is strictly below one. Moreover, we show that policies relying on either history state alone can incur linear expected regret when unchosen displays and realized choices shift utilities in opposite directions. Second, under unknown preferences, we show that our dynamic programming subroutine solves each linearized assortment problem to prescribed accuracy in time linear in catalog size for fixed capacity $K$ and tolerance with bounded inputs. Over $T$ periods with $p$ preference parameters, we further establish planning error bounds and an $\wt O(p\sqrt{KT})$ high-probability regret bound up to planning errors when cumulative choice sensitivity is bounded below one. Since parameter uncertainty only reweights stochastic single-item choices within the offered assortment while exposure updates remain deterministic, for a given parameter norm bound the leading estimation term depends on choice sensitivity rather than exposure sensitivity, catalog size, or basis dimension. Third, through simulations and an application to the KuaiRand-1K dataset, we show that accounting for both histories improves out-of-sample choice prediction, separates opposing exposure and choice effects alongside cross-category choice shifts, and yields substantial reward gains over static, myopic, single-history, and item-level benchmarks.

The remainder of the paper is organized as follows. Section~\ref{sec:model} introduces the ECD-MNL model and parameter identification. Section~\ref{sec:known_preferences} characterizes average-reward optimality, bias variation, and the value of joint modeling under known preferences. Section~\ref{sec:algorithm} presents online parameter estimation, assortment optimization, and epoch-based planning. Section~\ref{sec:theory} establishes regret and planning guarantees, Section~\ref{sec:numerical_experiments} reports simulation and KuaiRand-1K results, and Section~\ref{sec:conclusion} concludes. Proofs and additional details are provided in the Supplementary Material.

\paragraph{Notation.} For a nonnegative integer $n$, let $[n]=\{1,\ldots,n\}$ with $[0]=\emptyset$, let $I_n$ denote the $n\times n$ identity matrix, let $e_i^{(n)}$ denote the $i$th standard basis vector of $\bbR^n$ for $i\in[n]$, and let $\ind{\cdot}$ denote the indicator function. For a subset $\mathcal U\subset\bbR^n$, $\spn(\mathcal U)$ denotes its linear span. For column vectors $u_1,\ldots,u_k$, we write $(u_1,\ldots,u_k)=(u_1^\trans,\ldots,u_k^\trans)^\trans$. For a vector $x$, $[x]_i$ denotes its $i$th entry, $\|x\|_2$ denotes its Euclidean norm, $\|x\|_\infty$ denotes its supremum norm, and $\|x\|_H=(x^\trans Hx)^{1/2}$ for a positive semidefinite matrix $H$. For a matrix $B$, $[B]_{i,j}$ denotes its $(i,j)$ entry, $\|B\|_2$ denotes its spectral norm, $\|B\|_{\mathrm{F}}=\{\operatorname{tr}(B^\trans B)\}^{1/2}$ denotes its Frobenius norm, $\rho_{\mathrm{sp}}(B)$ denotes its spectral radius when $B$ is square, and $\lambda_{\min}(B)$ denotes its smallest eigenvalue when $B$ is symmetric. For sequences $x_n$ and $r_n>0$, $x_n=O(r_n)$ means that $|x_n|/r_n$ is bounded, $x_n=\Omega(r_n)$ means that $x_n/r_n$ is bounded below by a positive constant, and $\wt O$ suppresses logarithmic factors.

\section{ECD-MNL model and identification}\label{sec:model}

Consider a platform offering assortments from a catalog of $m$ items to a user over interaction periods $t=1,\ldots,T$. Each item $j\in[m]$ has a feature vector $b_j\in\bbR^d$ with $\|b_j\|_2\le 1$ and yields reward $r_j\in[0,R_{\max}]$ when chosen, where $R_{\max}>0$. At period $t$, based on past interactions, the platform displays an assortment of at most $K\in[m]$ items,
\[
A_t\in\calA_K=\{A\subseteq[m]:1\le |A|\le K\},
\]
observes the user's choice $Y_t\in A_t\cup\{0\}$, where $Y_t=0$ represents no choice with $b_0=0$ and $r_0=0$, and collects reward $r_{Y_t}$. The platform selects assortments sequentially to maximize long-run reward. When user preferences are unaffected by past interactions, each assortment affects only current reward and can be chosen myopically; when preferences evolve with interaction history, however, selecting $A_t$ requires balancing immediate reward against its effect on future demand.

\begin{figure}[!htb]
  \centering
  \includegraphics[width=0.94\linewidth]{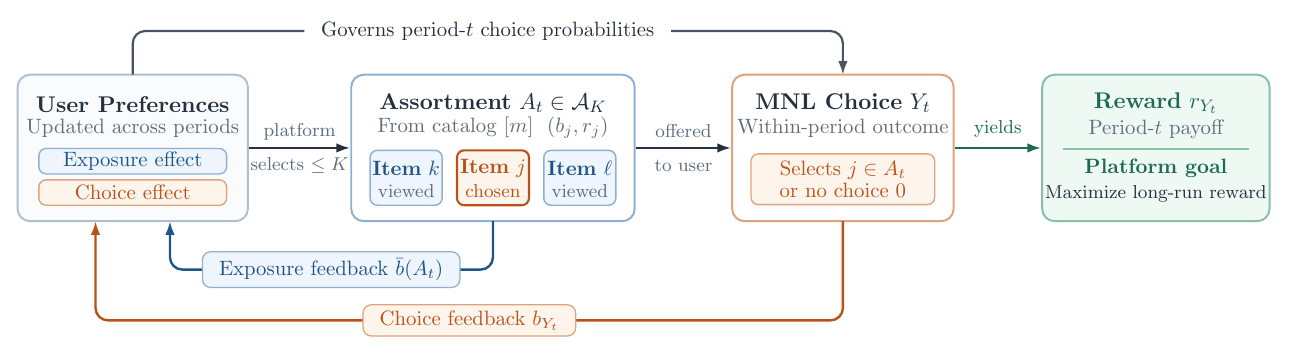}
  \caption{Sequential assortment selection, within-period MNL choice, and exposure-choice feedback.}
  \label{fig:procedure_mdp}
\end{figure}

As illustrated in Figure~\ref{fig:procedure_mdp}, $A_t$ can influence subsequent user preferences directly through the items displayed and indirectly through the choice $Y_t$ it induces. Specifically, if the platform offers $\{j,k\}$ and the user selects item $j$, then item $j$ is both viewed and chosen whereas item $k$ is viewed without being chosen; if $Y_t=0$, all displayed items are viewed without selection. Accordingly, we record the normalized feature vector of the displayed assortment,
\[
\bar b(A_t)=\frac{1}{K}\sum_{j\in A_t}b_j\in\bbR^d,
\]
together with the feature vector $b_{Y_t}\in\bbR^d$ of the realized choice, so that $\|\bar b(A_t)\|_2\le |A_t|/K\le 1$ and $\|b_{Y_t}\|_2\le 1$.

Given the displayed assortment $A_t$ at period $t$, we assume that the user selects $Y_t$ according to the MNL model \citep{mcfadden1974conditional,train2009discrete} with choice probabilities
\begin{equation}\label{eq:mnl_prob}
\begin{aligned}
\bbP(Y_t=j\mid a_t,A_t)&=\frac{\exp(b_j^\trans a_t)}{1+\sum_{\ell\in A_t}\exp(b_\ell^\trans a_t)}\ \mbox{for each}\ j\in A_t,\\
\bbP(Y_t=0\mid a_t,A_t)&=\frac{1}{1+\sum_{\ell\in A_t}\exp(b_\ell^\trans a_t)},
\end{aligned}
\end{equation}
where $a_t\in\bbR^d$ represents the user's history-dependent preference vector at period $t$. We further assume that past displays and choices shift $a_t$ across lags $\tau\ge 1$ according to
\[
a_t=a_0+\sum_{\tau=1}^{t-1}\bigl\{G_E(\tau)\bar b(A_{t-\tau})+G_C(\tau)b_{Y_{t-\tau}}\bigr\},
\]
where $a_0\in\bbR^d$ denotes a baseline preference vector and $G_E(\tau),G_C(\tau)\in\bbR^{d\times d}$ measure the lag-$\tau$ effects of displayed assortments and chosen items, respectively. Under this expansion, displaying item $k$ at period $t-\tau$ shifts item $j$'s utility $b_j^\trans a_t$ at period $t$ by $K^{-1}b_j^\trans G_E(\tau)b_k$ whether or not item $k$ is chosen, whereas selecting item $k$ adds the choice shift $b_j^\trans G_C(\tau)b_k$. These bilinear forms parameterize all $m^2$ item-to-item exposure and choice effects using $d^2$ entries each per lag, generalize directly to new items via item features \citep{lee2026lowrank}, and allow past displays or choices to shift utilities asymmetrically across different item features.

To summarize the growing interaction history, we parameterize the lag matrices in linear state-space form \citep{durbin2012time} as $G_E(\tau)=\sum_{q=1}^{q_E}\phi_{E,q}(\tau)G_{E,q}$ and $G_C(\tau)=\sum_{q=1}^{q_C}\phi_{C,q}(\tau)G_{C,q}$, with lag weights $\phi_{E,q}(\tau)=[\Gamma_E^{\tau-1}\iota_E]_q$ and $\phi_{C,q}(\tau)=[\Gamma_C^{\tau-1}\iota_C]_q$ for $\tau\ge 1$. Here, for integers $q_E,q_C\ge 1$, the input vectors $\iota_E=(\iota_{E,1},\ldots,\iota_{E,q_E})^\trans\in\bbR^{q_E}$, $\iota_C=(\iota_{C,1},\ldots,\iota_{C,q_C})^\trans\in\bbR^{q_C}$ and state transition matrices $\Gamma_E\in\bbR^{q_E\times q_E}$, $\Gamma_C\in\bbR^{q_C\times q_C}$ are pre-specified temporal basis parameters with $\rho_{\mathrm{sp}}(\Gamma_E)<1$ and $\rho_{\mathrm{sp}}(\Gamma_C)<1$ so that distant interactions decay and the lag weights are absolutely summable, whereas $\{G_{E,q}\}_{q=1}^{q_E}$ and $\{G_{C,q}\}_{q=1}^{q_C}$ in $\bbR^{d\times d}$ are parameter matrices to be estimated alongside $a_0$. Since rescaling $\phi_{E,q}$ or $\phi_{C,q}$ can be absorbed into $G_{E,q}$ or $G_{C,q}$, without loss of generality we take $\sum_{\tau=1}^\infty|\phi_{E,q}(\tau)|\le 1$ for $q\in[q_E]$ and $\sum_{\tau=1}^\infty|\phi_{C,q}(\tau)|\le 1$ for $q\in[q_C]$.
Substituting $G_E(\tau)$ and $G_C(\tau)$ into $a_t$ yields
\[
a_t=a_0+\sum_{q=1}^{q_E}G_{E,q}\left\{\sum_{\tau=1}^{t-1}\phi_{E,q}(\tau)\bar b(A_{t-\tau})\right\}+\sum_{q=1}^{q_C}G_{C,q}\left\{\sum_{\tau=1}^{t-1}\phi_{C,q}(\tau)b_{Y_{t-\tau}}\right\}.
\]
Setting $s_{t,q}^E=\sum_{\tau=1}^{t-1}\phi_{E,q}(\tau)\bar b(A_{t-\tau})\in\bbR^d$ for $q\in[q_E]$ and $s_{t,q}^C=\sum_{\tau=1}^{t-1}\phi_{C,q}(\tau)b_{Y_{t-\tau}}\in\bbR^d$ for $q\in[q_C]$, we let $s_t^E=(s_{t,1}^E,\ldots,s_{t,q_E}^E)\in\bbR^{q_E d}$, $s_t^C=(s_{t,1}^C,\ldots,s_{t,q_C}^C)\in\bbR^{q_C d}$, and $s_t=(s_t^E,s_t^C)\in\bbR^{d_s}$ with $d_s=(q_E+q_C)d$ denote the exposure state, choice state, and feature state, respectively, so that $a_t=a(s_t)=a_0+\sum_{q=1}^{q_E}G_{E,q}s_{t,q}^E+\sum_{q=1}^{q_C}G_{C,q}s_{t,q}^C$. Since $\phi_{E,q}(1)=\iota_{E,q}$ and $\phi_{E,q}(\tau+1)=\sum_{q'=1}^{q_E}[\Gamma_E]_{q,q'}\phi_{E,q'}(\tau)$, with analogous relations for $\phi_{C,q}$, the state $s_t$ updates from $s_1=0$ after $A_t$ is offered and $Y_t$ is observed via
\begin{equation}\label{eq:state_recursion}
\begin{aligned}
s_{t+1,q}^E&=\sum_{q'=1}^{q_E}[\Gamma_E]_{q,q'}s_{t,q'}^E+\iota_{E,q}\bar b(A_t)\ \mbox{for}\ q\in[q_E],\\
s_{t+1,q}^C&=\sum_{q'=1}^{q_C}[\Gamma_C]_{q,q'}s_{t,q'}^C+\iota_{C,q}b_{Y_t}\ \mbox{for}\ q\in[q_C],
\end{aligned}
\end{equation}
which defines the state transition map $s_{t+1}=F(s_t,\bar b(A_t),b_{Y_t})$. More generally, \eqref{eq:state_recursion} may start from any given initial state $s_1\in\bbR^{d_s}$, and substituting $a_t=a(s_t)$ into \eqref{eq:mnl_prob} together with \eqref{eq:state_recursion} defines the ECD-MNL model. 

It is interesting to remark that suitable choices of $\Gamma_E$ and $\iota_E$ accommodate three common lag structures, with $\Gamma_C$ and $\iota_C$ specified analogously.
\begin{enumerate}
\item[(a)] \emph{Geometric decay.} Setting $\Gamma_E=\operatorname{diag}(\rho_{E,1},\ldots,\rho_{E,q_E})$ and $\iota_{E,q}=1-\rho_{E,q}$ with $\rho_{E,q}\in[0,1)$ for $q\in[q_E]$ yields $\phi_{E,q}(\tau)=(1-\rho_{E,q})\rho_{E,q}^{\tau-1}$ across one or multiple distinct decay rates \citep{guadagni1983}.
\item[(b)] \emph{Non-monotone lags.} A non-diagonal matrix $\Gamma_E$ allows delayed peaks; for instance, $\Gamma_E=\bigl[\begin{smallmatrix}\rho_E & 0\\ 1-\rho_E & \rho_E\end{smallmatrix}\bigr]$ and $\iota_E=(1-\rho_E,0)^\trans$ with $\rho_E\in(0,1)$ generate unimodal weights $\phi_{E,2}(\tau)=(\tau-1)(1-\rho_E)^2\rho_E^{\tau-2}$ for $\tau\ge 2$ with $\phi_{E,2}(1)=0$, corresponding to a Pascal lag structure \citep{bultez1979}.
\item[(c)] \emph{Finite-$L$ lag windows.} Setting $q_E=L$, $[\Gamma_E]_{q,q'}=\ind{q=q'+1}$ for $q,q'\in[L]$, and $\iota_E=e_1^{(L)}$ yields $\phi_{E,q}(\tau)=\ind{\tau=q}$ for $q\in[L]$ and $\tau\ge 1$, so the shift matrix $\Gamma_E$ retains the last $L$ exposures directly \citep{clerici2024memory,he2026assortment}.
\end{enumerate}

Whereas $\Gamma_E,\iota_E$ and $\Gamma_C,\iota_C$ specify how past interactions accumulate over lags, $a_0$ and the parameter matrices $G_{E,q}$ and $G_{C,q}$ govern baseline utilities and how the two histories shift item utilities, allowing effects of either sign. For notational simplicity, we collect $a_0\in\bbR^d$ and the stacked columns of $G_{E,1},\ldots,G_{E,q_E}$ and $G_{C,1},\ldots,G_{C,q_C}$ into $\theta=(a_0,\theta_E,\theta_C)\in\bbR^p$, where $\theta_E\in\bbR^{q_E d^2}$, $\theta_C\in\bbR^{q_C d^2}$, and $p=d(1+d_s)=d+(q_E+q_C)d^2$. Correspondingly, letting $x_j(s)\in\bbR^p$ stack the columns of $b_j[1,s^\trans]\in\bbR^{d\times(1+d_s)}$ for each $s\in\bbR^{d_s}$ and $j\in[m]$, with $x_0(s)=0$ and $u_0(s;\theta)=0$, allows us to write item utilities linearly in $\theta$ as $u_j(s;\theta)=b_j^\trans a(s)=x_j(s)^\trans\theta$. Finally, using this linear representation, we establish conditions for identifying $\theta$ from the choice probabilities in \eqref{eq:mnl_prob}, both along a given assortment trajectory and across the assortment family $\calA_K$.

\begin{proposition}\label{thm:ec_identification}
Under the ECD-MNL model, $\theta$ satisfies the following identifiability properties.
\begin{enumerate}
\item[(i)] For any $t\ge 1$ and sequence $\{(s_\tau,A_\tau)\}_{\tau=1}^t\subset\bbR^{d_s}\times\calA_K$, $\theta$ is uniquely determined by the choice probabilities in \eqref{eq:mnl_prob} across $\tau\in[t]$ if and only if $\spn\{x_j(s_\tau):\tau\in[t],\ j\in A_\tau\}=\bbR^p$.
\item[(ii)] Suppose $\spn\{b_1,\ldots,b_m\}=\bbR^d$, $\spn\{\Gamma_E^{\tau-1}\iota_E:\tau\in[q_E]\}=\bbR^{q_E}$, and $\spn\{\Gamma_C^{\tau-1}\iota_C:\tau\in[q_C]\}=\bbR^{q_C}$. Starting from $s_1=0$ under \eqref{eq:state_recursion}, $\theta$ is uniquely determined by the choice probabilities in \eqref{eq:mnl_prob} across all $t\in[\max\{q_E,q_C\}+1]$, $A_t\in\calA_K$, and prior histories $\{(A_\tau,Y_\tau)\}_{\tau=1}^{t-1}$ with $A_\tau\in\calA_K$ and $Y_\tau\in A_\tau\cup\{0\}$.
\end{enumerate}
\end{proposition}

Proposition~\ref{thm:ec_identification}(i) implies that identifying $\theta$ along a single trajectory generally requires varying the offered assortments sufficiently over time. Meanwhile, the span conditions on $(\Gamma_E,\iota_E)$ and $(\Gamma_C,\iota_C)$ in Proposition~\ref{thm:ec_identification}(ii) require linearly independent lag profiles across components and are readily satisfied, in particular by the three common lag structures discussed above.

\section{Optimal assortments}\label{sec:known_preferences}

We first study optimal assortment selection when $\theta$ is known. With $\bar b(\emptyset)=0$, define the state space $\mathcal S\subset\bbR^{d_s}$ as the closed convex hull of all vectors $s=(s^E,s^C)$ with $s_q^E=\sum_{\tau=1}^\infty\phi_{E,q}(\tau)\bar b(A_\tau)$ for $q\in[q_E]$ and $s_q^C=\sum_{\tau=1}^\infty\phi_{C,q}(\tau)b_{y_\tau}$ for $q\in[q_C]$ over sequences $\{A_\tau\}_{\tau=1}^\infty\subset\{\emptyset\}\cup\calA_K$ and $\{y_\tau\}_{\tau=1}^\infty\subset\{0\}\cup[m]$. Recall that $\|b_j\|_2\le 1$, $\sum_{\tau=1}^\infty|\phi_{E,q}(\tau)|\le 1$, and $\sum_{\tau=1}^\infty|\phi_{C,q}(\tau)|\le 1$, so $\mathcal S$ is compact, convex, and invariant under \eqref{eq:state_recursion}, with $0\in\mathcal S$, $\|s_q^E\|_2\le 1$, $\|s_q^C\|_2\le 1$, and $\|x_j(s)\|_2\le L_x=\sqrt{1+q_E+q_C}$ for all $s\in\mathcal S$ and $j\in[m]$. Write $p_{\theta,y}(s,A)$ for the choice probability in \eqref{eq:mnl_prob} at $a_t=a(s)$. A nonanticipative policy $\pi$ selects each $A_t$ from prior observations and any exogenous randomization, with $Y_t$ drawn from $p_{\theta,\cdot}(s_t,A_t)$ conditional on the history through $A_t$. Write $\bbP_{\theta,s}^\pi$ and $\bbE_{\theta,s}^\pi$ for the induced probability and expectation from $s_1=s$, and define the long-run average reward $\rho_\theta^\pi(s)=\liminf_{T\to\infty}T^{-1}\bbE_{\theta,s}^\pi(\sum_{t=1}^T r_{Y_t})$ and optimal average reward $\rho_\theta^\dagger(s)=\sup_\pi\rho_\theta^\pi(s)$. To characterize $\rho_\theta^\dagger(s)$ and stationary optimal policies, consider the average-reward optimality equation \citep{puterman1994markov} in a scalar $\rho\in\bbR$ and a bounded bias function $h:\mathcal S\to\bbR$,
\begin{equation}\label{eqn:opt_bel_eqn}
\rho+h(s)=\max_{A\in\calA_K}\sum_{y\in A\cup\{0\}}p_{\theta,y}(s,A)\bigl[r_y+h\{F(s,\bar b(A),b_y)\}\bigr]\ \ \mbox{for}\ s\in\mathcal S.
\end{equation}

To measure how $h$ varies globally over $\mathcal S$ and across realized choices in \eqref{eqn:opt_bel_eqn}, define its span and choice span by
\[
\operatorname{sp}(h)=\sup_{s\in\mathcal S}h(s)-\inf_{s\in\mathcal S}h(s),\ \
\operatorname{sp}_C(h)=\sup_{\substack{s\in\mathcal S,\ A\in\calA_K\\y,y'\in A\cup\{0\}}}\abs{h\{F(s,\bar b(A),b_y)\}-h\{F(s,\bar b(A),b_{y'})\}}.
\]
Further define the choice and exposure sensitivities at lag $\tau\ge 1$ by
\[
\gamma_\theta^C(\tau)=\frac{1}{2}\max_{\substack{j\in[m]\\y,y'\in\{0\}\cup[m]}}\abs{b_j^\trans G_C(\tau)(b_y-b_{y'})},\ \
\gamma_\theta^E(\tau)=\frac{1}{2}\max_{\substack{j\in[m]\\A,A'\in\{\emptyset\}\cup\calA_K}}\abs{b_j^\trans G_E(\tau)\{\bar b(A)-\bar b(A')\}}.
\]
Letting $\bar\gamma_\theta^C=\sum_{\tau=1}^\infty\gamma_\theta^C(\tau)$ denote the cumulative choice sensitivity and $\bar\tau_\theta^C=\sum_{\tau=1}^\infty\tau\gamma_\theta^C(\tau)$ and $\bar\tau_\theta=\sum_{\tau=1}^\infty\tau\{\gamma_\theta^E(\tau)+\gamma_\theta^C(\tau)\}$ denote the lag-weighted sensitivities, we have the following result.

\begin{theorem}\label{thm:asymmetric_stability}
For every $\theta\in\bbR^p$, \eqref{eqn:opt_bel_eqn} admits a solution $(\rho,h)=(\rho_\theta^\dagger,h_\theta^\dagger)$ together with a stationary policy $A_\theta^\dagger:\mathcal S\to\calA_K$ attaining the maximum in \eqref{eqn:opt_bel_eqn} at $h=h_\theta^\dagger$ such that $\rho_\theta^\dagger(s)=\rho_\theta^{A_\theta^\dagger}(s)=\rho_\theta^\dagger$ for all $s\in\mathcal S$. Moreover, $h_\theta^\dagger:\mathcal S\to\bbR$ is Lipschitz continuous and satisfies
\begin{align}
\operatorname{sp}_C(h_\theta^\dagger)
&\le\frac{R_{\max}\bar\gamma_\theta^C}{\max\bigl\{1-\bar\gamma_\theta^C,\ (p_\theta^0/2)^{2\bar\tau_\theta^C}\bigr\}},\label{eq:asym_local}\\
\operatorname{sp}(h_\theta^\dagger)
&\le\frac{R_{\max}\bar\tau_\theta}{\max\bigl\{1-\bar\gamma_\theta^C,\ (p_\theta^0/2)^{2\bar\tau_\theta}\bigr\}},\label{eq:asym_global}
\end{align}
where $p_\theta^0=\inf_{s\in\mathcal S,A\in\calA_K}p_{\theta,0}(s,A)\ge(1+Ke^{\|\theta\|_2 L_x})^{-1}$.
\end{theorem}

Theorem~\ref{thm:asymmetric_stability} establishes a constant optimal average reward and derives explicit bias bounds on the continuous state space $\mathcal S$ for every $\theta\in\bbR^p$, whereas general average-reward reinforcement learning treats bias span on finite states as an external complexity parameter \citep{fruit2018efficient,zurek2025spanagnostic}. Moreover, \eqref{eq:asym_local} depends on $\theta$ only through $\bar\gamma_\theta^C$, $\bar\tau_\theta^C$, and $p_\theta^0$; in particular, when $\bar\gamma_\theta^C<1$, both denominators are at least $1-\bar\gamma_\theta^C>0$, yielding the choice-span bound $\operatorname{sp}_C(h_\theta^\dagger)\le R_{\max}\bar\gamma_\theta^C/(1-\bar\gamma_\theta^C)$ independent of the exposure sensitivities $\{\gamma_\theta^E(\tau)\}_{\tau\ge 1}$ and the span bound $\operatorname{sp}(h_\theta^\dagger)\le R_{\max}\bar\tau_\theta/(1-\bar\gamma_\theta^C)$ linear in $\gamma_\theta^E(\tau)$ through $\bar\tau_\theta$, without requiring $\sum_{\tau=1}^\infty\gamma_\theta^E(\tau)<1$.

We next show that omitting either interaction history can incur linear expected regret even when $\theta$ is known. For $H\in\{E,C\}$, let $\Pi_H$ denote the class of nonanticipative policies whose assortment $A_t$ at each period $t$ depends only on $(t,s_t^H)$ and exogenous randomization. Since $s_t^E$ is determined by $(s_1^E,A_1,\ldots,A_{t-1})$ under \eqref{eq:state_recursion}, $\Pi_E$ consists of open-loop policies that do not adapt to realized choices $\{Y_t\}_{t\ge 1}$, whereas policies in $\Pi_C$ adapt only to past choices through $s_t^C$ without tracking unchosen displays. For simplicity, consider $K\ge 1$ and $m\ge 2K$ items with orthonormal features $b_j=e_j^{(d)}$ for $d\ge m$, common reward $r_j=r>0$, and baseline utility $b_j^\trans a_0=\bar u_0\in\bbR$ for $j\in[m]$. Setting $q_E=q_C=1$, $\Gamma_E=\Gamma_C=0$, $\iota_E=\iota_C=1$, $G_{E,1}=K\psi_E I_d$, and $G_{C,1}=\psi_C I_d$ for $\psi_E,\psi_C\in\bbR$ yields $u_j(s_t;\theta)=\bar u_0+\psi_E\ind{j\in A_{t-1}}+\psi_C\ind{Y_{t-1}=j}$ for $t\ge 2$ and $j\in[m]$ under \eqref{eq:state_recursion}.

\begin{proposition}\label{prop:multi_item}
In the setting above, whenever $\psi_E(\psi_E+\psi_C)<0$, there exist constants $c_0,C_0>0$ depending only on $(m,K,r,\bar u_0,\psi_E,\psi_C)$ such that every $s\in\mathcal S$ and $\pi\in\Pi_E\cup\Pi_C$ satisfy
\[
T\rho_\theta^\dagger-\bbE_{\theta,s}^\pi\left(\sum_{t=1}^T r_{Y_t}\right)\ge c_0 T-C_0\ \ \mbox{for all}\ T\ge 1.
\]
\end{proposition}

When $\psi_E(\psi_E+\psi_C)<0$ in Proposition~\ref{prop:multi_item}, unchosen displays and realized choices shift utilities to opposite sides of $\bar u_0$, whether through exposure fatigue and choice reinforcement with $\psi_E<0<\psi_E+\psi_C$ or exposure buildup and choice satiation with $\psi_E>0>\psi_E+\psi_C$. Optimal assortments must therefore treat the chosen item differently from unchosen displayed items; policies in $\Pi_E$ do not observe $Y_{t-1}$, whereas policies in $\Pi_C$ observe $s_t^C=0$ after no choice and lose track of prior displays, so both classes incur linear expected regret.

\section{Algorithm}\label{sec:algorithm}

This section develops an epoch-based optimistic algorithm for online assortment optimization when the true parameter $\theta^*$ is unknown. At the start of each epoch, the algorithm updates the parameter estimate and confidence set, forms item-level exploration bonuses, and computes the assortment policy via approximate optimistic planning.

\subsection{Online parameter estimation}\label{sec:learning}

Recall that item utilities are linear in $\theta$ as $u_j(s;\theta)=x_j(s)^\trans\theta$ with $x_0(s)=0$ and $\|x_j(s)\|_2\le L_x$ on $\mathcal S$. We assume $\theta^*\in\Theta$, where $\Theta=\{\theta\in\bbR^p:\|\theta\|_2\le S_\theta\}$ for a given $S_\theta>0$.

The negative log-likelihood of $Y_\tau$ conditional on $(s_\tau,A_\tau)$ is
\[
\ell_\tau(\theta)=\log\left\{1+\sum_{j\in A_\tau}\exp\bigl(x_j(s_\tau)^\trans\theta\bigr)\right\}-x_{Y_\tau}(s_\tau)^\trans\theta.
\]
For $t\ge 0$ and $\lambda>0$, define the penalized maximum likelihood estimator and its regularized Hessian by
\begin{equation}\label{eq:penalized_mle}
\wh\theta_t=\argmin_{\theta\in\Theta}\left\{\sum_{\tau=1}^t\ell_\tau(\theta)+\frac{\lambda}{2}\|\theta\|_2^2\right\},\ \
H_t=\lambda I_p+\sum_{\tau=1}^t\nabla^2\ell_\tau(\wh\theta_t),
\end{equation}
with $\wh\theta_0=0$ and $H_0=\lambda I_p$. Given $\delta\in(0,1)$ and confidence radii $\{\beta_t(\delta)\}_{t\ge 0}$, at the start of epoch $k$ with $t_k$ observations we form the confidence set
\begin{equation}\label{eq:ec_confidence_set}
\calC_k=\bigl\{\theta\in\Theta:\|\theta-\wh\theta_{t_k}\|_{H_{t_k}}\le\beta_{t_k}(\delta)\bigr\}.
\end{equation}

\begin{proposition}\label{thm:anytime_confidence}
Suppose $\theta^*\in\Theta$. Under any nonanticipative policy from $s_1\in\mathcal S$, for any $\delta\in(0,1)$ and $\lambda>0$, let $\bar\zeta=4S_\theta L_x$, $\chi(z)=\int_0^1(1-u)e^{-uz}du$, and $c_{p,\lambda}=\frac{p}{2}-\log\bbP\bigl(\|Z\|_2\le\sqrt{e\lambda}/(4L_x)\bigr)$ for $Z\sim\mathrm N(0,I_p)$, and set
\[
\beta_t(\delta)=\{\chi(2\bar\zeta)\}^{-1/2}\left\{\frac{\lambda}{2}S_\theta^2+\log\frac{1}{\delta}+\frac{p}{2}\log\left(1+\frac{tL_x^2}{p\lambda}\right)+c_{p,\lambda}\right\}^{1/2}
\]
for $t\ge 0$. Then the following properties hold.
\begin{enumerate}
\item[(i)] Simultaneously across all epochs,
\begin{equation}\label{eq:anytime_confidence_main}
\bbP\bigl(\theta^*\in\calC_k\ \mbox{for all}\ k\ge 1\bigr)\ge 1-\delta.
\end{equation}
\item[(ii)] With probability at least $1-\delta$, every $t\ge 1$ simultaneously satisfies
\begin{equation}\label{eq:l2_error_bound}
\|\wh\theta_t-\theta^*\|_2\le\frac{\beta_t(\delta)}{\sqrt{\lambda+p_{0,\min}^2 e^{-S_\theta L_x}\lambda_{\min}(\Sigma_t)}},
\end{equation}
where $p_{0,\min}=(1+Ke^{S_\theta L_x})^{-1}\le\inf_{\theta\in\Theta}p_\theta^0$ and $\Sigma_t=\sum_{\tau=1}^t\sum_{j\in A_\tau}x_j(s_\tau)x_j(s_\tau)^\trans$. Consequently, whenever $\lambda_{\min}(\Sigma_t)/\log(e+t)\to\infty$ in probability as $t\to\infty$, the estimator is consistent, with $\|\wh\theta_t-\theta^*\|_2\to 0$ in probability.
\end{enumerate}
\end{proposition}

In Proposition~\ref{thm:anytime_confidence}(i), since $\{\chi(2\bar\zeta)\}^{-1}\le 8S_\theta L_x+2$ and $c_{p,\lambda}=O\bigl(p\log(e+pL_x^2/\lambda)\bigr)$, fixing $\lambda$, $S_\theta$, and $L_x$ yields $\beta_t(\delta)=O\bigl(\sqrt{p\log(e+p+t)+\log(1/\delta)}\bigr)$, matching the $\wt O(\sqrt{p\log t})$ scaling of online linear and MNL confidence bounds \citep{abbasi2011,lee2025confidence}. In part~(ii), $\lambda_{\min}(\Sigma_t)>0$ is equivalent to the span condition in Proposition~\ref{thm:ec_identification}(i), and $\lambda_{\min}(\Sigma_t)=\Omega(t)$ yields $\|\wh\theta_t-\theta^*\|_2=O\bigl(\sqrt{\{p\log(e+p+t)+\log(1/\delta)\}/t}\bigr)$ via \eqref{eq:l2_error_bound} for fixed $K$.

\subsection{Optimistic assortment planning}\label{sec:optimistic_assortment}

To plan assortments at epoch $k$, we approximate the bias function in \eqref{eqn:opt_bel_eqn} on $\mathcal S$ by $h_\eta(s)=\Phi(s)^\trans\eta$ \citep{defarias2003linear,liao2022batch}, where $\Phi:\bbR^{d_s}\to\bbR^M$ is pre-specified and continuously differentiable on an open neighborhood of $\mathcal S$ with $\Phi(0)=0$ and $\sup_{s\in\mathcal S}\|\Phi(s)\|_2\le L_\Phi$. For given $S_\eta,B_C>0$, we restrict $\eta$ to a compact convex set $\Theta_\eta\subseteq\{\eta\in\bbR^M:\|\eta\|_2\le S_\eta,\ \operatorname{sp}_C(h_\eta)\le B_C\}$ containing $0$, bounding $\operatorname{sp}_C(h_\eta)$ separately from $\|\eta\|_2$ since $\operatorname{sp}_C(h_{\theta^*}^\dagger)$ in \eqref{eq:asym_local} can be much smaller than $\operatorname{sp}(h_{\theta^*}^\dagger)$ in \eqref{eq:asym_global}.

Since $\theta^*$ is unknown, at epoch $k$ we evaluate choice probabilities at $\wh\theta_{t_k}$ and account for parameter uncertainty over $\calC_k$ via an item-level exploration bonus. As $r_y+h_\eta\{F(s,\bar b(A),b_y)\}$ varies across $y\in A\cup\{0\}$ by at most $R_{\max}+B_C$ for any $\eta\in\Theta_\eta$, we set
\[
v_{k,j}(s)=(R_{\max}+B_C)\Bigl\{\beta_{t_k}(\delta)\|x_j(s)\|_{H_{t_k}^{-1}}+\wt c_2\beta_{t_k}^2(\delta)\|x_j(s)\|_{H_{t_k}^{-1}}^2\Bigr\}\ \mbox{for}\ j\in[m],
\]
with $v_{k,0}(s)=0$ and $\wt c_2=3\int_0^1(1-u)e^{u\bar\zeta}du$. We then define the optimistic Bellman operator on bounded functions $h:\mathcal S\to\bbR$ by
\[
(T_k h)(s)=\max_{A\in\calA_K}\sum_{y\in A\cup\{0\}}p_{\wh\theta_{t_k},y}(s,A)\bigl[r_y+v_{k,y}(s)+h\{F(s,\bar b(A),b_y)\}\bigr].
\]
Writing $(T_{\theta^*}h)(s)$ for the right-hand side of \eqref{eqn:opt_bel_eqn} at $\theta=\theta^*$, we show in the Supplementary Material that $(T_k h_\eta)(s)\ge(T_{\theta^*}h_\eta)(s)$ for all $s\in\mathcal S$ and $\eta\in\Theta_\eta$ whenever $\theta^*\in\calC_k$.

In $(T_k h_\eta)(s)$, maximizing over $A\in\calA_K$ would reduce to a static capacity-constrained MNL problem \citep{rusmevichientong2010dynamic} if the next state depended only on $y$ \citep{ie2019slateq,lee2025preference}, whereas here $h_\eta\{F(s,\bar b(A),b_y)\}$ couples all items in $A$ through $\bar b(A)$. By the linearity of \eqref{eq:state_recursion} in $\bar b(A)$, we therefore retain $h_\eta\{F(s,0,b_y)\}$ and linearize the exposure increment using the gradient at $F(s,0,0)$,
\begin{equation}\label{eq:bias_linearization}
h_\eta\{F(s,\bar b(A),b_y)\}\approx h_\eta\{F(s,0,b_y)\}+\sum_{j\in A}\xi_{\eta,j}(s),
\end{equation}
where $\xi_{\eta,j}(s)=K^{-1}\sum_{q=1}^{q_E}\iota_{E,q}\nabla_{s_q^E}h_\eta\{F(s,0,0)\}^\trans b_j$ for $j\in[m]$ is independent of $y$. Substituting \eqref{eq:bias_linearization} into $(T_k h_\eta)(s)$ leads to the linearized assortment problem
\begin{equation}\label{eq:sp_assort_problem}
\mathcal Q(w,\wt r,\wt r_0,\xi)=\max_{A\in\calA_K}Q(A),\ \ \mbox{where}\ Q(A)=\sum_{j\in A}\xi_j+\frac{\wt r_0+\sum_{j\in A}w_j\wt r_j}{1+\sum_{j\in A}w_j},
\end{equation}
with $w=(w_1,\ldots,w_m)^\trans$, $\wt r=(\wt r_1,\ldots,\wt r_m)^\trans$, $\xi=(\xi_1,\ldots,\xi_m)^\trans$, $w_j=\exp\{x_j(s)^\trans\wh\theta_{t_k}\}$, $\xi_j=\xi_{\eta,j}(s)$, and $\wt r_y=r_y+v_{k,y}(s)+h_\eta\{F(s,0,b_y)\}-\min_{y'\in\{0\}\cup[m]}\bigl[r_{y'}+v_{k,y'}(s)+h_\eta\{F(s,0,b_{y'})\}\bigr]\ge 0$ for $y\in\{0\}\cup[m]$.

In \eqref{eq:sp_assort_problem}, future choice values enter inside the MNL fraction through $\wt r_j$, whereas exposure effects enter outside as unconditional display adjustments $\xi_j\in\bbR$ of either sign. Unlike the $\xi=0$ case, exact maximization in \eqref{eq:sp_assort_problem} is NP-hard even when $\xi_j\le 0$ represents fixed display costs \citep{kunnumkal2019tractable,leitner2024exact}, motivating us to reformulate \eqref{eq:sp_assort_problem} over an auxiliary weight bound $W$ and develop a dynamic programming approximation scheme. Specifically, since $\wt r_0\ge 0$ and $\wt r_j\ge 0$, replacing the denominator $1+\sum_{j\in A}w_j$ in \eqref{eq:sp_assort_problem} by $1+W$ for any $W\ge\sum_{j\in A}w_j$ never increases the fraction and leaves it unchanged at $W=\sum_{j\in A}w_j$. With $w_{\min}=\min_{j\in[m]}w_j$ and $W_{\max}=\max_{A\in\calA_K}\sum_{j\in A}w_j$, \eqref{eq:sp_assort_problem} is therefore equivalent to
\begin{equation}\label{eq:variational_identity}
\mathcal Q(w,\wt r,\wt r_0,\xi)=\max_{W\in[w_{\min},W_{\max}]}\left\{\frac{\wt r_0}{1+W}+\max_{\substack{A\in\calA_K\\\sum_{j\in A}w_j\le W}}\sum_{j\in A}\left(\xi_j+\frac{w_j\wt r_j}{1+W}\right)\right\}.
\end{equation}
For each fixed $W$, the inner problem in \eqref{eq:variational_identity} maximizes the additive score $\sum_{j\in A}\{\xi_j+w_j\wt r_j/(1+W)\}$ over $A\in\calA_K$ subject to $\sum_{j\in A}w_j\le W$, reducing to a cardinality-constrained knapsack problem. Relaxing $\sum_{j\in A}w_j\le W$ with a multiplier $\mu\ge 0$ chosen by fixed-depth bisection yields the $O(m)$ Lagrangian upper bound $U_{\mathrm{LP}}(W)=\wt r_0/(1+W)+\mu W+\max_{A\in\calA_K}\sum_{j\in A}\{\xi_j+w_j\wt r_j/(1+W)-\mu w_j\}$ on \eqref{eq:variational_identity} at $W$. Given $\varepsilon>0$, the subroutine $\operatorname{AssortOpt}$ in Algorithm~\ref{alg:assort_opt} discretizes $1+W$ over a geometric grid \citep{desir2022capacitated}, prunes dominated grid points using $U_{\mathrm{LP}}(W)$, and solves the remaining inner problems by dynamic programming over quantized positive item scores \citep{caprara2000approximation}.

\begin{algorithm}[!thb]
\caption{Subroutine $\operatorname{AssortOpt}$}
\label{alg:assort_opt}
\KwIn{$w\in(0,\infty)^m$, $\wt r\in[0,\infty)^m$, $\wt r_0\ge 0$, $\xi\in\bbR^m$, capacity $K$, tolerance $\varepsilon>0$.}
Set $\bar R=\max\{\wt r_0,\max_{j\in[m]}\wt r_j\}$; if $\bar R=0$, return $A^\varepsilon\in\argmax_{A\in\calA_K}\sum_{j\in A}\xi_j$\;
Form grid $1+W_\ell=\min\bigl\{1+W_{\max},(1+w_{\min})\{1+\varepsilon/(2\bar R)\}^\ell\bigr\}$ for $\ell=0,\ldots,N_W$ up to the first $W_{N_W}=W_{\max}$\;
Initialize $\wh A=\{j^*\}$ with $j^*\in\argmax_{j\in[m]}Q(\{j\})$\;
\For{$\ell=0,\ldots,N_W$}{
    Set $\mathcal I_\ell=\bigl\{j\in[m]:w_j\le W_\ell,\ \xi_j+w_j\wt r_j/(1+W_\ell)>0\bigr\}$\;
    \If{$\mathcal I_\ell\ne\emptyset$ and $U_{\mathrm{LP}}(W_\ell)>Q(\wh A)+\varepsilon/2$}{
        Set $z_j=\bigl\lfloor 2K\{\xi_j+w_j\wt r_j/(1+W_\ell)\}/\varepsilon\bigr\rfloor$ for $j\in\mathcal I_\ell$\;
        Find $A_\ell\subseteq\mathcal I_\ell$ with $1\le |A_\ell|\le K$ and $\sum_{j\in A_\ell}w_j\le W_\ell$ maximizing $\sum_{j\in A_\ell}z_j$ by dynamic programming\;
        If $Q(A_\ell)>Q(\wh A)$, set $\wh A\leftarrow A_\ell$\;
    }
}
Return $A^\varepsilon=\wh A$\;
\end{algorithm}

\begin{theorem}\label{prop:sp_assort}
For any $w\in(0,\infty)^m$, $\wt r\in[0,\infty)^m$, $\wt r_0\ge 0$, $\xi\in\bbR^m$, and $\varepsilon>0$, the subroutine $\operatorname{AssortOpt}(w,\wt r,\wt r_0,\xi;\varepsilon)$ in Algorithm~\ref{alg:assort_opt} returns an assortment $A^\varepsilon\in\calA_K$ attaining at least $\mathcal Q(w,\wt r,\wt r_0,\xi)-\varepsilon$ in \eqref{eq:sp_assort_problem} in time $O\bigl(mK^2\bigl[1+(1+\bar R/\varepsilon)\log\{(1+W_{\max})/(1+w_{\min})\}\bigr]\bigl[1+K(\bar R+\max_{j\in[m]}|\xi_j|)/\varepsilon\bigr]\bigr)$, where $\bar R=\max\{\wt r_0,\max_{j\in[m]}\wt r_j\}$.
\end{theorem}

For fixed $(K,\varepsilon)$ and bounded inputs, Theorem~\ref{prop:sp_assort} solves single-state assortment selection in \eqref{eq:sp_assort_problem} at given $(\wh\theta_{t_k},H_{t_k},\eta)$ over $\calA_K$ in $O(m)$ time, and forming $(w,\wt r,\wt r_0,\xi)$ likewise takes $O(m)$ operations for fixed $p$ and $M$.

Algorithm~\ref{alg:ec_sp_ucb} embeds $\operatorname{AssortOpt}$ into an epoch-based online procedure. At the start of epoch $k$, after updating $\wh\theta_{t_k}$ and $H_{t_k}$ via \eqref{eq:penalized_mle}, we form a nonempty finite set $\mathcal S_k\subset\mathcal S$ of visited and simulated states and run approximate policy iteration from $\eta=0$. Given the current iterate, each step applies $\operatorname{AssortOpt}$ to \eqref{eq:sp_assort_problem} to select $A_s\in\calA_K$ for $s\in\mathcal S_k$, minimizes
\begin{equation}\label{eq:bellman_ridge}
\sum_{s\in\mathcal S_k}\Bigl(\rho+h_\eta(s)-\sum_{y\in A_s\cup\{0\}}p_{\wh\theta_{t_k},y}(s,A_s)\bigl[r_y+v_{k,y}(s)+h_\eta\{F(s,\bar b(A_s),b_y)\}\bigr]\Bigr)^2+\lambda_\eta\|\eta\|_2^2
\end{equation}
over $(\rho,\eta)\in\bbR\times\bbR^M$ for $\lambda_\eta>0$, and takes a damped update toward the projection of the minimizing $\eta$ onto $\Theta_\eta$. After a fixed number of steps, the final iterate gives $\eta_k\in\Theta_\eta$ and $h_k(s)=\Phi(s)^\trans\eta_k$. Within epoch $k$, $\wh\theta_{t_k}$ and $h_k$ remain fixed while each $A_t$ is selected via $\operatorname{AssortOpt}$ at tolerance $\varepsilon_{D,k}>0$ and curvature is accumulated in $\Lambda_t=\Lambda_{t-1}+\nabla^2\ell_t(\wh\theta_{t_k})$ with $\Lambda_0=\lambda I_p$. Ending the epoch once $\det(\Lambda_t)\ge 2\det(\Lambda_{t_k})$ or $t\ge 2t_k+1$ amortizes estimation and planning while still refreshing $(\wh\theta_{t_k},h_k,\varepsilon_{D,k})$ when $\Lambda_t$ grows slowly.

\begin{algorithm}[!thb]
\caption{Optimistic Online Assortment Learning and Planning}
\label{alg:ec_sp_ucb}
\KwIn{Horizon $T$; failure probability $\delta$; initial state $s_1$; regularization $(\lambda,\lambda_\eta)$; tolerances $\{\varepsilon_{D,k}\}_{k\ge 1}$.}
Set $\Lambda_0=\lambda I_p$ and $t=1$\;
\For{epoch $k=1,2,\ldots$ \emph{while} $t\le T$}{
    Set $t_k=t-1$, obtain $(\wh\theta_{t_k},H_{t_k})$ by \eqref{eq:penalized_mle}, and fit $\eta_k\in\Theta_\eta$ and $h_k(s)=\Phi(s)^\trans\eta_k$ on $\mathcal S_k\subset\mathcal S$ via \eqref{eq:bellman_ridge}\;
    \While{$t\le T$, $\det(\Lambda_{t-1})<2\det(\Lambda_{t_k})$, and $t\le 2t_k+1$}{
        Compute $(w,\wt r,\wt r_0,\xi)$ at $s_t$ as in \eqref{eq:sp_assort_problem} and obtain $A_t=\operatorname{AssortOpt}(w,\wt r,\wt r_0,\xi;\varepsilon_{D,k})$\;
        Offer $A_t$, observe $Y_t$, update $s_{t+1}=F(s_t,\bar b(A_t),b_{Y_t})$ and $\Lambda_t=\Lambda_{t-1}+\nabla^2\ell_t(\wh\theta_{t_k})$, and set $t\leftarrow t+1$\;
    }
}
\end{algorithm}

\section{Regret and planning guarantees}\label{sec:theory}

In this section, we analyze the cumulative regret $\Reg(T)=T\rho_{\theta^*}^\dagger-\sum_{t=1}^T r_{Y_t}$ of Algorithm~\ref{alg:ec_sp_ucb} over $T$ periods from any initial state $s_1\in\mathcal S$. Beyond parameter estimation error and the optimization tolerance $\varepsilon_{D,k}$ of $\operatorname{AssortOpt}$, each epoch $k$ approximates the bias function by $h_k$ and applies the exposure linearization \eqref{eq:bias_linearization} in $\bar b(A)$. We quantify these two planning errors at epoch $k$ by
\[
\begin{aligned}
\varepsilon_{\mathrm{bel},k}&=\min\bigl\{\operatorname{sp}(T_k h_k-h_k),\ \operatorname{sp}(T_{\theta^*}h_k-h_k)\bigr\},\\
\varepsilon_{\mathrm{lin},k}&=\max_{\substack{s\in\mathcal S,\ A\in\calA_K\\y\in A\cup\{0\}}}\abs{h_k\{F(s,\bar b(A),b_y)\}-h_k\{F(s,0,b_y)\}-\sum_{j\in A}\xi_{\eta_k,j}(s)}.
\end{aligned}
\]
Combining Theorem~\ref{thm:asymmetric_stability} with Proposition~\ref{thm:anytime_confidence} and Theorem~\ref{prop:sp_assort} yields the following regret bound.

\begin{theorem}\label{thm:regret}
Suppose $\theta^*\in\Theta$. For any $T\ge 1$, $\delta\in(0,1)$, and $s_1\in\mathcal S$, Algorithm~\ref{alg:ec_sp_ucb} with failure probability $\delta/2$ satisfies, with probability at least $1-\delta$,
\begin{align}
\Reg(T)&\le C(R_{\max}+B_C)\left\{\beta_T(\delta/2)\sqrt{\frac{Tp}{p_{0,\min}}\log\left(1+\frac{TL_x^2}{p\lambda}\right)}+\frac{\beta_T^2(\delta/2)p}{p_{0,\min}}\log\left(1+\frac{TL_x^2}{p\lambda}\right)\right\}\nonumber\\
&\phantom{\le}+CB_\Phi p\log\left(1+\frac{TL_x^2}{p\lambda}\right)+\sum_{k=1}^{N_T}|\mathcal T_k|\bigl(\varepsilon_{\mathrm{bel},k}+2\varepsilon_{\mathrm{lin},k}+\varepsilon_{D,k}\bigr),\label{eq:main_regret_bound}
\end{align}
where $B_\Phi=\sup_{\eta\in\Theta_\eta}\operatorname{sp}(h_\eta)\le 2L_\Phi S_\eta$, $N_T$ is the number of epochs up to period $T$, $\mathcal T_k\subseteq[T]$ is the set of periods in epoch $k$, and $C>0$ depends only on $(S_\theta,L_x,\lambda)$.
\end{theorem}

Theorem~\ref{thm:regret} relies on confidence coverage \eqref{eq:anytime_confidence_main} rather than consistency of $\wh\theta_t$, and holds for any $\eta_k\in\Theta_\eta$ chosen at the start of epoch $k$. In \eqref{eq:main_regret_bound}, the estimation terms on the first line scale with $R_{\max}+B_C$, whereas $B_\Phi$ enters only the $O(p\log T)$ term on the second line. Setting $\varepsilon_{D,k}=R_{\max}(t_k+1)^{-1/2}$ in $\operatorname{AssortOpt}$ gives $\sum_{k=1}^{N_T}|\mathcal T_k|\varepsilon_{D,k}\le 2\sqrt{2}R_{\max}\sqrt{T}$ as shown in the Supplementary Material, while the planning errors $\varepsilon_{\mathrm{bel},k}$ and $\varepsilon_{\mathrm{lin},k}$ enter additively.

Suppose $\bar\gamma_{\theta^*}^C\le 1-\kappa_C$ for a known margin $\kappa_C\in(0,1)$, so that setting $B_C=R_{\max}(1-\kappa_C)/\kappa_C$ ensures $\operatorname{sp}_C(h_{\theta^*}^\dagger)\le B_C$ by \eqref{eq:asym_local} with $R_{\max}+B_C=R_{\max}/\kappa_C$. Holding $(S_\theta,L_x,\lambda,\delta)$ fixed gives $p_{0,\min}^{-1}=O(K)$ and $\beta_T(\delta/2)=\wt O(\sqrt{p})$, so once $T\ge p\beta_T^2(\delta/2)\log\{1+TL_x^2/(p\lambda)\}/p_{0,\min}$, the estimation terms in \eqref{eq:main_regret_bound} simplify to $\wt O\bigl((R_{\max}/\kappa_C)p\sqrt{KT}\bigr)$, independent of the exposure sensitivities $\{\gamma_{\theta^*}^E(\tau)\}_{\tau\ge 1}$, catalog size $m$, and basis dimension $M$. We next bound the planning errors $\varepsilon_{\mathrm{bel},k}$ and $\varepsilon_{\mathrm{lin},k}$.

\begin{proposition}\label{prop:planning_errors}
Under the conditions of Theorem~\ref{thm:regret}, the following properties hold for every epoch $k\in[N_T]$.
\begin{enumerate}
\item[(i)] There exist a constant $\rho_k^\dagger\in\bbR$ and a Lipschitz continuous function $h_k^\dagger:\mathcal S\to\bbR$ satisfying $\rho_k^\dagger+h_k^\dagger(s)=(T_k h_k^\dagger)(s)$ for all $s\in\mathcal S$, and
\[
\varepsilon_{\mathrm{bel},k}\le 2\min\bigl\{\operatorname{sp}(h_k-h_{\theta^*}^\dagger),\ \operatorname{sp}(h_k-h_k^\dagger)\bigr\},
\]
where $h_{\theta^*}^\dagger$ is the bias function from Theorem~\ref{thm:asymmetric_stability}.
\item[(ii)] If $\|\nabla_{s^E}h_k(s^E,s^C)-\nabla_{s^E}h_k(\wt s^E,\wt s^C)\|_2\le L_{k,EE}\|s^E-\wt s^E\|_2+L_{k,EC}\|s^C-\wt s^C\|_2$ for all $(s^E,s^C),(\wt s^E,\wt s^C)\in\mathcal S$ with $L_{k,EE},L_{k,EC}\ge 0$, then
\[
\varepsilon_{\mathrm{lin},k}\le\frac{1}{2}L_{k,EE}\|\iota_E\|_2^2+L_{k,EC}\|\iota_E\|_2\|\iota_C\|_2.
\]
\end{enumerate}
\end{proposition}

In Proposition~\ref{prop:planning_errors}(i), since $h_{\theta^*}^\dagger$ is Lipschitz continuous on $\mathcal S\subseteq[-1,1]^{d_s}$ by Theorem~\ref{thm:asymmetric_stability}, $\inf_{\eta_k\in\Theta_\eta}\varepsilon_{\mathrm{bel},k}$ can be made arbitrarily small by choosing a sufficiently rich basis $\Phi$ and set $\Theta_\eta$. For instance, taking a centered tensor-product quadratic B-spline basis $\Phi$ \citep{deboor1978practical} on $[-1,1]^{d_s}$ with knot spacing $2/n$ and $\Theta_\eta=\{\eta\in\bbR^M:\|\eta\|_\infty\le D,\ \operatorname{sp}_C(h_\eta)\le B_C\}$ yields $\inf_{\eta_k\in\Theta_\eta}\varepsilon_{\mathrm{bel},k}=O(1/n)$ at fixed $(d_s,\theta^*)$ whenever $D\ge\operatorname{sp}(h_{\theta^*}^\dagger)$ and $B_C\ge\operatorname{sp}_C(h_{\theta^*}^\dagger)$. Since $B_C$ is fixed and $B_\Phi\le 2D$ regardless of $M$, increasing $M$ affects planning computation rather than the estimation and $O(p\log T)$ terms in \eqref{eq:main_regret_bound}. In part~(ii), for fixed $S_\eta$ and any basis $\Phi$ with Lipschitz continuous component gradients on $[-1,1]^{d_s}$, the Lipschitz condition holds with $(L_{k,EE},L_{k,EC})$ uniformly bounded across epochs. In particular, if $h_k(s)$ is the sum of a linear function of $s^E$ and a function of $s^C$, then $L_{k,EE}=L_{k,EC}=0$ and $\varepsilon_{\mathrm{lin},k}=0$; when $\Phi(s)$ includes nonlinear or cross terms in $s^E$, such as a quadratic basis in $s$, $\varepsilon_{\mathrm{lin},k}$ is bounded quadratically in $\iota_{E,q}=1-\rho_{E,q}$ and $\iota_{C,q}=1-\rho_{C,q}$ under geometric decay and vanishes as all $\rho_{E,q}$ and $\rho_{C,q}$ approach one.

\section{Numerical experiments}\label{sec:numerical_experiments}

In this section, we evaluate ECD-MNL and Algorithm~\ref{alg:ec_sp_ucb} through synthetic simulations and an empirical application to the KuaiRand-1K video recommendation dataset. For online assortment selection across both studies, we compare ECD-MNL against its myopic counterpart ECD-Myopic, which sets $h_k\equiv 0$ while retaining the same parameter estimation and exploration bonuses, together with three nested submodels implemented under the same scheme, namely the exposure-only submodel (ED-MNL) with $\theta_C=0$, the choice-only submodel (CD-MNL) with $\theta_E=0$, and the static MNL submodel (I-MNL) with $\theta_E=\theta_C=0$. We also include the static nested logit model (NL; \citealp{train2009discrete}), which partitions items into category nests $g_j\in[\bar g]$ with dissimilarity parameters $\nu_g\in(0,1]$ and choice probabilities $\exp(b_j^\trans a_0/\nu_{g_j})V_{g_j}^{\nu_{g_j}-1}/(1+\sum_{g=1}^{\bar g} V_g^{\nu_g})$ for $j\in A_t$, where $V_g=\sum_{\ell\in A_t:g_\ell=g}\exp(b_\ell^\trans a_0/\nu_g)$. Finally, we include the history-dependent MNL model (HD-MNL; \citealp{he2026assortment}), which corresponds to restricting ED-MNL to standard basis features $b_j=e_j^{(m)}$, a finite-$L$ lag window, and diagonal exposure matrices, yielding utilities $\beta_j^0+\sum_{\tau=1}^L\beta_j^\tau\ind{j\in A_{t-\tau}}$ with $m(L+1)$ item-specific parameters.

\subsection{Simulation}\label{sec:simulation}

We consider three synthetic examples with $K=8$, $d=3$, and single geometric decay components $q_E=q_C=1$, giving $d_s=6$ and $p=21$. Items are balanced across $\bar g=6$ categories $g_j\in[6]$. Specifically, nonnegative unit-norm features $b_j\in\bbR^3$ are generated by small perturbations around six category centers, with Categories~1 and~2 centered at $e_1^{(3)}$ and $e_2^{(3)}$, Categories~3 and~4 near $e_3^{(3)}$, and Categories~5 and~6 combining $e_3^{(3)}$ with moderate weights on $e_1^{(3)}$ and $e_2^{(3)}$.

\textbf{Example~1.} We first vary the catalog size $m\in\{200,500,1000\}$ in a cross-category setting where displaying lower-reward items raises utility for a medium-reward category and choosing from that category raises utility for a high-reward category. Specifically, we draw $r_j\sim\mathrm{Uniform}[9.2,10]$ for $g_j=1$, $\mathrm{Uniform}[2.2,2.6]$ for $g_j=2$, $\mathrm{Uniform}[0.5,0.8]$ for $g_j\in\{3,4\}$, and $\mathrm{Uniform}[1.4,1.7]$ for $g_j\in\{5,6\}$, and set $\rho_{E,1}=0.55$, $\rho_{C,1}=0.35$, $a_0=(-3.1,-3.45,-1.25)^\trans$, and nonzero entries $[G_{E,1}]_{1,1}=-1.6$, $[G_{E,1}]_{2,3}=6.2$, and $[G_{C,1}]_{1,2}=1.92$, giving $\bar\gamma_{\theta^*}^C=0.96<1$.

\textbf{Example~2.} We next fix $m=300$ and vary $c\in\{0.60,0.75,0.90\}$ to scale opposing effects within the high-reward categories, where past displays lower utility whereas past choices raise it. Specifically, we draw $r_j\sim\mathrm{Uniform}[8.2,10]$ for $g_j\in\{1,2\}$ and $\mathrm{Uniform}[2.2,3]$ for $g_j\in\{3,4,5,6\}$, and set $\rho_{E,1}=0.6$, $\rho_{C,1}=0.15$, $a_0=(0.45,0.45,-0.25)^\trans$, $G_{E,1}$ with rows $c(-4.6,-2.2,1)$, $c(-2.2,-4.6,1)$, and $(0,0,0)$, and $G_{C,1}=\operatorname{diag}(1.5c,1.5c,0)$, giving $\bar\gamma_{\theta^*}^C=0.75c<1$.

\textbf{Example~3.} Finally, we fix $m=500$ with the rewards of Example~2 and fit ECD-MNL as in Example~2 under misspecified utilities. Specifically, for $\kappa\in\{0,0.3,0.6\}$, choices are generated under item utilities $b_j^\trans\{a_0+\bar G_E\sum_{\tau=1}^6\alpha_{E,\tau}\bar b(A_{t-\tau})+\bar G_C\sum_{\tau=1}^6\alpha_{C,\tau}b_{Y_{t-\tau}}\}+\kappa\sigma_j(\frac{2}{3}\ind{j\in A_{t-1}}+\frac{1}{3}\ind{j\in A_{t-2}})$ with $A_{t'}=\emptyset$ and $Y_{t'}=0$ for $t'\le 0$, where $a_0=(0.42,0.42,-0.25)^\trans$, $\bar G_E$ has rows $(-4.2,-2,0.9)$, $(-2,-4.2,0.9)$, and $(0,0,0)$, and $\bar G_C=\operatorname{diag}(1.35,1.35,0)$, lag weights $\alpha_E=(0.2,\allowbreak 0.34,\allowbreak 0.22,\allowbreak 0.12,\allowbreak 0.08,\allowbreak 0.04)^\trans$ and $\alpha_C=(0.48,\allowbreak 0.27,\allowbreak 0.14,\allowbreak 0.06,\allowbreak 0.03,\allowbreak 0.02)^\trans$, and independent uniform signs $\sigma_j\in\{-1,1\}$.

\begin{figure}[!htb]
\centering
\includegraphics[width=\linewidth]{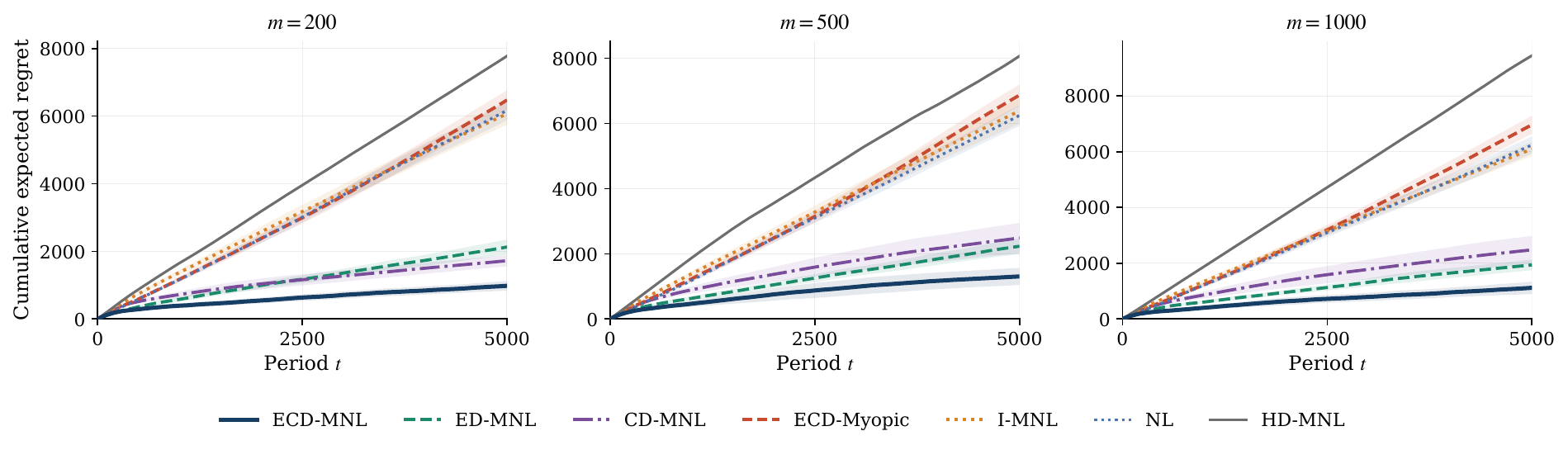}
\caption{Mean cumulative expected regret in Example~1.}
\label{fig:set1_regret}
\end{figure}

\begin{figure}[!htb]
\centering
\includegraphics[width=\linewidth]{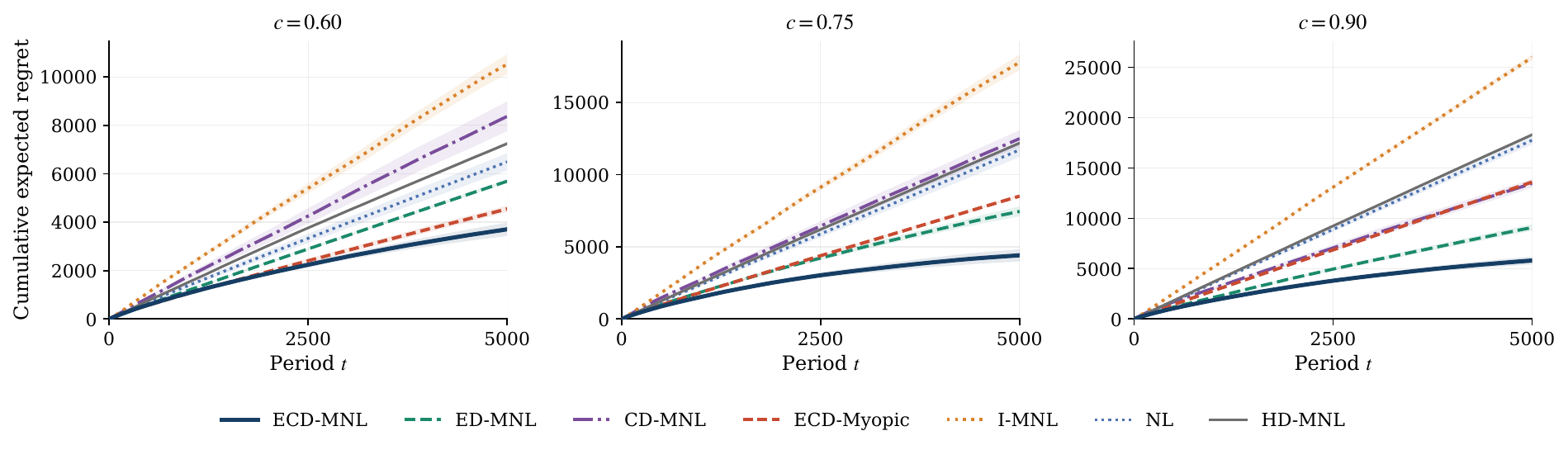}
\caption{Mean cumulative expected regret in Example~2.}
\label{fig:set2_regret}
\end{figure}

\begin{figure}[!htb]
\centering
\includegraphics[width=\linewidth]{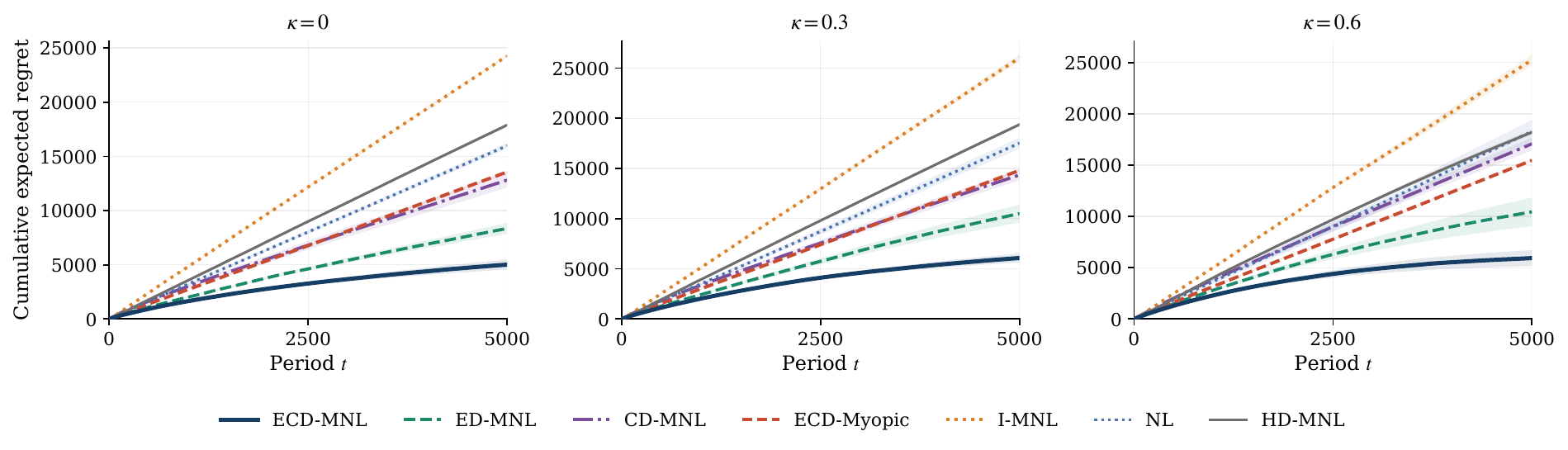}
\caption{Mean cumulative expected regret in Example~3.}
\label{fig:set3_regret}
\end{figure}

For each setting, we run $30$ paired trajectories of length $T=5000$, approximating the bias function in Algorithm~\ref{alg:ec_sp_ucb} with a quadratic polynomial basis $\Phi(s)$ consisting of $s$, its coordinate squares, and products between coordinates of $s^E$ and $s^C$. Figures~\ref{fig:set1_regret}-\ref{fig:set3_regret} report the mean cumulative expected regret relative to the benchmark long-run average reward under the true data-generating model, with shaded pointwise $95\%$ confidence intervals. Implementation details and additional simulation results are provided in the Supplementary Material.

It is evident that ECD-MNL achieves the lowest final cumulative expected regret across all settings, whereas the static benchmarks I-MNL and NL cannot adapt to interaction history and incur steep linear regret. In Example~1, ECD-MNL, ED-MNL, and CD-MNL exhibit substantially slower regret growth than ECD-Myopic, which ignores future state transitions and rarely displays lower-reward items to raise demand for higher-reward categories, while ECD-MNL further improves over the two single-history submodels by tracking both the exposure shift toward Category~2 and the choice shift toward Category~1. Moreover, ECD-MNL's final regret remains stable as $m$ increases from $200$ to $1000$ under its fixed parameter dimension $p$, whereas HD-MNL degrades as its $3m$ item-specific parameters grow with $m$. In Example~2, where exposure fatigue and choice reinforcement act in opposite directions as in Proposition~\ref{prop:multi_item}, ECD-MNL's advantage over ECD-Myopic and ED-MNL widens steadily as $c$ increases, reflecting the growing benefit of forward planning and joint history adaptation under stronger history effects, while CD-MNL incurs more than twice the regret of ECD-MNL at every $c$. In Example~3, ECD-MNL with $q_E=q_C=1$ maintains a clear lead across $\kappa\in\{0,0.3,0.6\}$, remaining robust to non-monotone multi-lag histories and item-level perturbations, whereas estimating the $3m$ item-specific parameters in HD-MNL incurs substantial error.

\subsection{KuaiRand-1K dataset}\label{sec:real_data}

We next analyze user-video interaction logs from Kuaishou's two-column recommendation interface in the KuaiRand-1K dataset \citep{gao2022kuairand}, publicly available at \url{https://kuairand.com/}. Grouping each user's impressions at timestamp $t$ into an assortment $A_t$ of up to $K=15$ videos, we define $Y_t\in A_t$ as the video with the longest viewing duration among those achieving a valid view, setting $Y_t=0$ if none achieves a valid view. Splitting the $32$-day study window into $22$ training, $5$ validation, and $5$ test days yields $318$ users with at least $50$ training and $20$ validation assortments, totaling $167{,}497$ training, $46{,}449$ validation, and $40{,}243$ test assortments.

\begin{figure}[!htb]
\centering
\includegraphics[width=0.78\linewidth]{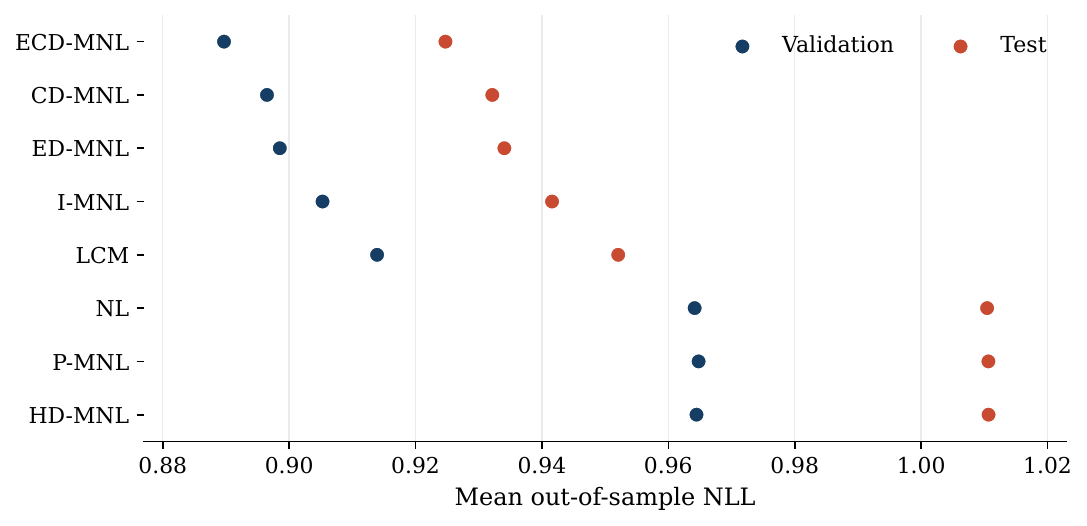}
\caption{Mean out-of-sample NLL on KuaiRand-1K.}
\label{fig:real_nll}
\end{figure}

Since only $0.16\%$ of displayed videos appeared in the user's preceding $20$ assortments, we construct item features $b_j\in\bbR^6$ with $\|b_j\|_2\le 1$ from video metadata via principal component analysis retaining five components selected by the broken-stick rule \citep{jolliffe2002principal} together with an intercept coordinate. Assigning each tagged video to its most frequent tag further partitions all videos into $\bar g=8$ content categories $g_j\in[8]$, comprising Categories~$1$-$6$ for the six most frequent tags together with residual tagged and untagged groups. For out-of-sample choice prediction, we fit user-specific ECD-MNL, ED-MNL, CD-MNL, and I-MNL models sequentially with $q_E=q_C=1$, scoring each assortment before updating that user's parameter estimate. We compare them against four shared-parameter benchmarks fitted across users on training data and refitted through validation for testing, namely pooled MNL (P-MNL; \citealp{mcfadden1974conditional}) sharing a single $a_0\in\bbR^d$ in I-MNL, latent class MNL (LCM; \citealp{greene2003latent,bernstein2019dynamic}) mixing $U$ I-MNL classes with parameters $a_{0,1},\ldots,a_{0,U}\in\bbR^d$ by each user's posterior class probabilities given prior choices, NL, and HD-MNL with shared utilities $b_j^\trans a_0+\sum_{\tau=1}^L\beta_\tau\ind{j\in A_{t-\tau}}$. All tuning parameters are selected by validation negative log-likelihood (NLL), and Figure~\ref{fig:real_nll} reports the mean out-of-sample NLL across the validation and test assortments. Implementation details and additional empirical results are provided in the Supplementary Material.

As shown in Figure~\ref{fig:real_nll}, ECD-MNL attains the lowest mean NLL on both the validation and test splits. Both CD-MNL and ED-MNL improve over I-MNL, while ECD-MNL improves further by incorporating both histories, suggesting that past exposures and realized choices provide complementary predictive information. The four shared-parameter benchmarks exhibit higher mean NLLs, with LCM outperforming NL, P-MNL, and HD-MNL by accommodating class-level preference heterogeneity across users. Moreover, one-sided paired Wilcoxon signed-rank tests on user-level cumulative test NLL favor ECD-MNL over all seven benchmarks, with $p$-values below $4\times 10^{-10}$ in every comparison.

\begin{figure}[!htb]
\centering
\includegraphics[width=\linewidth]{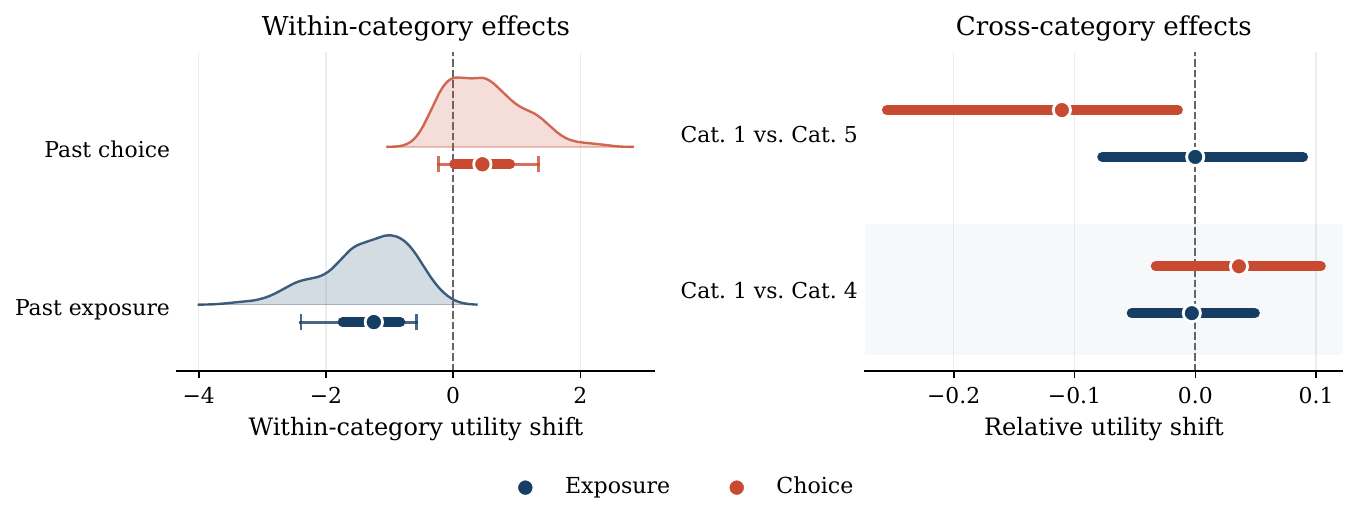}
\caption{Fitted exposure and choice effects across users on KuaiRand-1K. Markers and thick bars show user medians and interquartile ranges, with thin lines and shaded curves on the left showing $10$th-$90$th percentiles and kernel densities.}
\label{fig:real_cumulative_responses}
\end{figure}

Beyond predictive accuracy, we examine how past exposures and choices shift user preferences across the $318$ users. For the six specific tag categories $g\in[6]$, let $\mu_g\in\bbR^6$ denote the mean feature vector of Category~$g$ and $\bar\mu_g=\mu_g/\|\mu_g\|_2$ its normalized direction. For each user, we measure within-category effects relative to no choice by averaging $\mu_g^\trans G_{E,1}\bar\mu_g$ and $\mu_g^\trans G_{C,1}\bar\mu_g$ across $g\in[6]$ weighted by category video counts, and measure cross-category effects on Category~1 relative to Category~$g'$ by $(\mu_1-\mu_{g'})^\trans G_{E,1}\bar\mu_{g'}$ and $(\mu_1-\mu_{g'})^\trans G_{C,1}\bar\mu_{g'}$ for $g'\in\{4,5\}$, where taking $\mu_1-\mu_{g'}$ cancels common intercept shifts. Figure~\ref{fig:real_cumulative_responses} plots the fitted within-category effects under ECD-MNL on the left and these cross-category effects on the right.

On the left of Figure~\ref{fig:real_cumulative_responses}, within-category exposure effects are negative for all $318$ users whereas choice effects are positive for most users, matching Figure~\ref{fig:kuairand_stylized} and the opposing effects in Proposition~\ref{prop:multi_item}. On the right, relative exposure effects center near zero in user median once common intercept shifts cancel, whereas realized choices induce systematic cross-category shifts across users. Specifically, in the video metadata, Category~1 consists of short clips with a median duration of $18$ seconds, Category~4 consists of static picture posts, and Category~5 consists of longer videos with a median duration of $47$ seconds. Choosing from Category~4 raises the median utility of Category~1 relative to Category~4, suggesting a shift from static picture posts toward short video clips, whereas choosing from Category~5 lowers Category~1 utility relative to Category~5 across the interquartile range, consistent with sustained viewing of longer videos.

\begin{figure}[!htb]
\centering
\includegraphics[width=\linewidth]{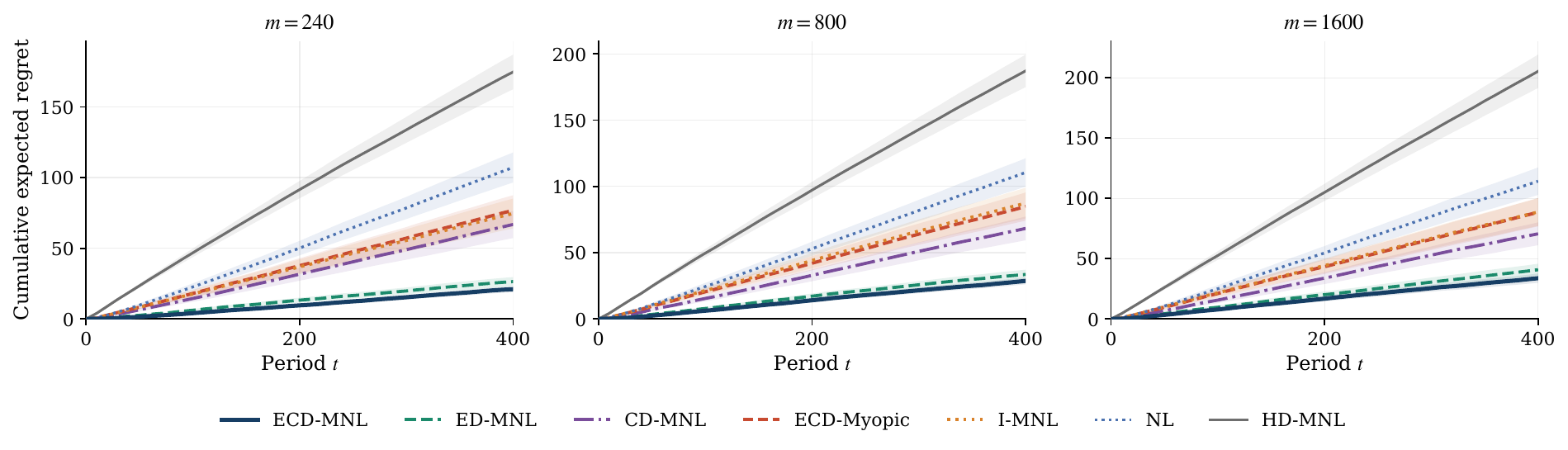}
\caption{Mean cumulative expected regret on KuaiRand-1K.}
\label{fig:real_assortment_reward}
\end{figure}

Finally, we evaluate online assortment selection over $T=400$ periods per user at capacity $K=15$ across candidate catalogs of sizes $m\in\{240,800,1600\}$, constructed from the first seven days by selecting the $30$, $100$, and $200$ most frequently displayed videos in each of the eight content categories, with rewards $r_j\in[0,5]$ rescaled linearly from smoothed valid-view rates. User choices are simulated from each user's ECD-MNL model with parameter $\theta^*$ fitted on pre-test data, while all seven online policies are initialized from their respective pre-test estimates and updated online. Figure~\ref{fig:real_assortment_reward} reports the mean cumulative expected regret relative to the full-information planning benchmark under each user's pre-test ECD-MNL model across the $318$ users, with shaded pointwise $95\%$ confidence intervals.

Figure~\ref{fig:real_assortment_reward} further demonstrates that ECD-MNL incurs the lowest cumulative expected regret across all three catalog sizes, outperforming ED-MNL with one-sided paired Wilcoxon $p$-values of $8.7\times 10^{-3}$, $2.4\times 10^{-2}$, and $9.7\times 10^{-3}$ at $m=240$, $800$, and $1600$, respectively, and outperforming the other five benchmarks with $p$-values below $7\times 10^{-11}$. Static, myopic, and choice-only policies repeatedly select items of high current utility and accumulate exposure fatigue, whereas negative display adjustments $\xi_{\eta_k,j}(s)<0$ in \eqref{eq:sp_assort_problem} lead ECD-MNL and ED-MNL to balance immediate reward against future demand, raising mean reward under ECD-MNL by $6.8\%$-$8.0\%$ over I-MNL. Since every offered assortment updates exposure even without a choice and exposure fatigue is pervasive across users, accounting for exposure captures most of this planning gain. However, incorporating choice history in ECD-MNL yields further gains among users with larger $\bar\gamma_{\theta^*}^C$, reaching $2.3\%$-$2.8\%$ higher mean reward than ED-MNL in the top quartile with one-sided paired Wilcoxon $p$-values below $2\times 10^{-3}$ across all three catalog sizes.

\section{Conclusion}\label{sec:conclusion}

This paper studies online assortment optimization under the ECD-MNL model, in which displayed assortments and realized user choices shape future preferences through separate linear recursions on item features. We establish parameter identification and show under known preferences that every parameter vector admits a constant optimal average reward and a Lipschitz continuous bias function on continuous states, while policies relying on either history state alone can incur linear expected regret when unchosen displays and realized choices act in opposite directions. For unknown preferences, we combine epoch-based penalized maximum likelihood estimation with smooth basis approximation of the bias function, exposure linearization, and dynamic programming over total attraction weight, solving each linearized assortment problem to prescribed accuracy in time linear in catalog size for fixed capacity $K$ and tolerance with bounded inputs. We further establish planning error bounds and an $\wt O(p\sqrt{KT})$ high-probability regret bound up to planning errors when cumulative choice sensitivity is bounded below one, whose leading estimation term for a given parameter norm bound depends on choice sensitivity rather than exposure sensitivity, catalog size, or basis dimension. Simulations and an application to the KuaiRand-1K dataset confirm that joint modeling improves out-of-sample choice prediction, separates opposing exposure and choice effects alongside cross-category choice shifts, and achieves lower regret than static, myopic, single-history, and item-level benchmarks across catalog sizes.

\bibliography{ref}

\begin{thebibliography}{}

\bibitem[Abbasi-Yadkori et~al., 2011]{abbasi2011}
Abbasi-Yadkori, Y., P{\'a}l, D., and Szepesv{\'a}ri, C. (2011).
\newblock Improved algorithms for linear stochastic bandits.
\newblock In {\em Advances in Neural Information Processing Systems},
  volume~24, pages 2312--2320.

\bibitem[Agrawal et~al., 2019]{agrawal2019mnl}
Agrawal, S., Avadhanula, V., Goyal, V., and Zeevi, A. (2019).
\newblock {MNL}-bandit: A dynamic learning approach to assortment selection.
\newblock {\em Operations Research}, 67(5):1453--1485.

\bibitem[Baucells and Sarin, 2010]{baucells2010}
Baucells, M. and Sarin, R.~K. (2010).
\newblock Predicting utility under satiation and habit formation.
\newblock {\em Management Science}, 56(2):286--301.

\bibitem[Bernstein et~al., 2019]{bernstein2019dynamic}
Bernstein, F., Modaresi, S., and Saur{\'e}, D. (2019).
\newblock A dynamic clustering approach to data-driven assortment
  personalization.
\newblock {\em Management Science}, 65(5):2095--2115.

\bibitem[Braun and Moe, 2013]{braun2013online}
Braun, M. and Moe, W.~W. (2013).
\newblock Online display advertising: Modeling the effects of multiple
  creatives and individual impression histories.
\newblock {\em Marketing Science}, 32(5):753--767.

\bibitem[Bronnenberg et~al., 2012]{bronnenberg2012evolution}
Bronnenberg, B.~J., Dub{\'e}, J.-P., and Gentzkow, M. (2012).
\newblock The evolution of brand preferences: Evidence from consumer migration.
\newblock {\em American Economic Review}, 102(6):2472--2508.

\bibitem[Bultez and Naert, 1979]{bultez1979}
Bultez, A.~V. and Naert, P.~A. (1979).
\newblock Does lag structure really matter in optimizing advertising
  expenditures?
\newblock {\em Management Science}, 25(5):454--465.

\bibitem[Cao and Sun, 2019]{cao2019dynamic}
Cao, J. and Sun, W. (2019).
\newblock Dynamic learning of sequential choice bandit problem under marketing
  fatigue.
\newblock In {\em Proceedings of the AAAI Conference on Artificial
  Intelligence}, volume~33, pages 3264--3271.

\bibitem[Caprara et~al., 2000]{caprara2000approximation}
Caprara, A., Kellerer, H., Pferschy, U., and Pisinger, D. (2000).
\newblock Approximation algorithms for knapsack problems with cardinality
  constraints.
\newblock {\em European Journal of Operational Research}, 123(2):333--345.

\bibitem[Caro and {Mart{\'i}nez-de-Alb{\'e}niz}, 2012]{caro2012product}
Caro, F. and {Mart{\'i}nez-de-Alb{\'e}niz}, V. (2012).
\newblock Product and price competition with satiation effects.
\newblock {\em Management Science}, 58(7):1357--1373.

\bibitem[Chae et~al., 2019]{chae2019wearout}
Chae, I., Bruno, H.~A., and Feinberg, F.~M. (2019).
\newblock Wearout or weariness? {Measuring} potential negative consequences of
  online ad volume and placement on website visits.
\newblock {\em Journal of Marketing Research}, 56(1):57--75.

\bibitem[Chen et~al., 2020]{chen2020contextualassortment}
Chen, X., Wang, Y., and Zhou, Y. (2020).
\newblock Dynamic assortment optimization with changing contextual information.
\newblock {\em Journal of Machine Learning Research}, 21(216):1--44.

\bibitem[Clerici et~al., 2024]{clerici2024memory}
Clerici, G., Laforgue, P., and Cesa-Bianchi, N. (2024).
\newblock Linear bandits with memory.
\newblock {\em Transactions on Machine Learning Research}.

\bibitem[de~Boor, 1978]{deboor1978practical}
de~Boor, C. (1978).
\newblock {\em A Practical Guide to Splines}, volume~27 of {\em Applied
  Mathematical Sciences}.
\newblock Springer-Verlag, New York.

\bibitem[de~Farias and Van~Roy, 2003]{defarias2003linear}
de~Farias, D.~P. and Van~Roy, B. (2003).
\newblock The linear programming approach to approximate dynamic programming.
\newblock {\em Operations Research}, 51(6):850--865.

\bibitem[D{\'e}sir et~al., 2022]{desir2022capacitated}
D{\'e}sir, A., Goyal, V., and Zhang, J. (2022).
\newblock Capacitated assortment optimization: Hardness and approximation.
\newblock {\em Operations Research}, 70(2):893--904.

\bibitem[Durbin and Koopman, 2012]{durbin2012time}
Durbin, J. and Koopman, S.~J. (2012).
\newblock {\em Time Series Analysis by State Space Methods}.
\newblock Oxford University Press, Oxford, 2nd edition.

\bibitem[Fruit et~al., 2018]{fruit2018efficient}
Fruit, R., Pirotta, M., Lazaric, A., and Ortner, R. (2018).
\newblock Efficient bias-span-constrained exploration-exploitation in
  reinforcement learning.
\newblock In {\em Proceedings of the 35th International Conference on Machine
  Learning}, volume~80 of {\em Proceedings of Machine Learning Research}, pages
  1578--1586. PMLR.

\bibitem[Gao et~al., 2022]{gao2022kuairand}
Gao, C., Li, S., Zhang, Y., Chen, J., Li, B., Lei, W., Jiang, P., and He, X.
  (2022).
\newblock {KuaiRand}: An unbiased sequential recommendation dataset with
  randomly exposed videos.
\newblock In {\em Proceedings of the 31st ACM International Conference on
  Information and Knowledge Management}, pages 3953--3957. Association for
  Computing Machinery.

\bibitem[Greene and Hensher, 2003]{greene2003latent}
Greene, W.~H. and Hensher, D.~A. (2003).
\newblock A latent class model for discrete choice analysis: Contrasts with
  mixed logit.
\newblock {\em Transportation Research Part B: Methodological}, 37(8):681--698.

\bibitem[Guadagni and Little, 1983]{guadagni1983}
Guadagni, P.~M. and Little, J. D.~C. (1983).
\newblock A logit model of brand choice calibrated on scanner data.
\newblock {\em Marketing Science}, 2(3):203--238.

\bibitem[He et~al., 2026]{he2026assortment}
He, T., Zhang, Y., and Zheng, H. (2026).
\newblock Assortment optimization under history-dependent effects.
\newblock {\em Operations Research}, 74(5):2672--2693.

\bibitem[Ie et~al., 2019]{ie2019slateq}
Ie, E., Jain, V., Wang, J., Narvekar, S., Agarwal, R., Wu, R., Cheng, H.-T.,
  Chandra, T., and Boutilier, C. (2019).
\newblock {SlateQ}: A tractable decomposition for reinforcement learning with
  recommendation sets.
\newblock In {\em Proceedings of the Twenty-Eighth International Joint
  Conference on Artificial Intelligence}, pages 2592--2599.

\bibitem[Jolliffe, 2002]{jolliffe2002principal}
Jolliffe, I.~T. (2002).
\newblock {\em Principal Component Analysis}.
\newblock Springer, New York, 2nd edition.

\bibitem[Kallus and Udell, 2020]{kallus2020}
Kallus, N. and Udell, M. (2020).
\newblock Dynamic assortment personalization in high dimensions.
\newblock {\em Operations Research}, 68(4):1020--1037.

\bibitem[Kleinberg and Immorlica, 2018]{kleinberg2018recharging}
Kleinberg, R. and Immorlica, N. (2018).
\newblock Recharging bandits.
\newblock In {\em 2018 {IEEE} 59th Annual Symposium on Foundations of Computer
  Science}, pages 309--319. IEEE.

\bibitem[Koren, 2009]{koren2009temporal}
Koren, Y. (2009).
\newblock Collaborative filtering with temporal dynamics.
\newblock In {\em Proceedings of the 15th {ACM SIGKDD} International Conference
  on Knowledge Discovery and Data Mining}, pages 447--456.

\bibitem[Kunnumkal and {Mart{\'i}nez-de-Alb{\'e}niz},
  2019]{kunnumkal2019tractable}
Kunnumkal, S. and {Mart{\'i}nez-de-Alb{\'e}niz}, V. (2019).
\newblock Tractable approximations for assortment planning with product costs.
\newblock {\em Operations Research}, 67(2):436--452.

\bibitem[Lattin, 1987]{lattin1987}
Lattin, J.~M. (1987).
\newblock A model of balanced choice behavior.
\newblock {\em Marketing Science}, 6(1):48--65.

\bibitem[Lee and Oh, 2025a]{lee2025preference}
Lee, J. and Oh, M.-H. (2025a).
\newblock Combinatorial reinforcement learning with preference feedback.
\newblock In {\em Proceedings of the 42nd International Conference on Machine
  Learning}, volume 267 of {\em Proceedings of Machine Learning Research},
  pages 33515--33575. PMLR.

\bibitem[Lee and Oh, 2025b]{lee2025confidence}
Lee, J. and Oh, M.-H. (2025b).
\newblock Improved online confidence bounds for multinomial logistic bandits.
\newblock In {\em Proceedings of the 42nd International Conference on Machine
  Learning}, volume 267 of {\em Proceedings of Machine Learning Research},
  pages 33576--33615. PMLR.

\bibitem[Lee et~al., 2026]{lee2026lowrank}
Lee, S.~J., Sun, W.~W., and Liu, Y. (2026).
\newblock Low-rank online dynamic assortment with dual contextual information.
\newblock {\em Journal of the American Statistical Association}, pages 1--13.

\bibitem[Leitner et~al., 2024]{leitner2024exact}
Leitner, M., Lodi, A., Roberti, R., and Sole, C. (2024).
\newblock An exact method for (constrained) assortment optimization problems
  with product costs.
\newblock {\em INFORMS Journal on Computing}, 36(2):479--494.

\bibitem[Leqi et~al., 2021]{leqi2021rebounding}
Leqi, L., K{\i}l{\i}n{\c{c}}-Karzan, F., Lipton, Z.~C., and Montgomery, A.~L.
  (2021).
\newblock Rebounding bandits for modeling satiation effects.
\newblock In {\em Advances in Neural Information Processing Systems},
  volume~34, pages 4003--4014.

\bibitem[Liao et~al., 2022]{liao2022batch}
Liao, P., Qi, Z., Wan, R., Klasnja, P., and Murphy, S.~A. (2022).
\newblock Batch policy learning in average reward {M}arkov decision processes.
\newblock {\em The Annals of Statistics}, 50(6):3364--3387.

\bibitem[McFadden, 1974]{mcfadden1974conditional}
McFadden, D. (1974).
\newblock Conditional logit analysis of qualitative choice behavior.
\newblock In Zarembka, P., editor, {\em Frontiers in Econometrics}, pages
  105--142. Academic Press, New York.

\bibitem[Park et~al., 2025]{park2025mnlrl}
Park, J., Kwon, J., and Lee, D. (2025).
\newblock Infinite-horizon reinforcement learning with multinomial logit
  function approximation.
\newblock In {\em Proceedings of the 28th International Conference on
  Artificial Intelligence and Statistics}, volume 258 of {\em Proceedings of
  Machine Learning Research}, pages 361--369. PMLR.

\bibitem[Puterman, 1994]{puterman1994markov}
Puterman, M.~L. (1994).
\newblock {\em Markov Decision Processes: Discrete Stochastic Dynamic
  Programming}.
\newblock John Wiley \& Sons.

\bibitem[Rafieian, 2023]{rafieian2023adaptive}
Rafieian, O. (2023).
\newblock Optimizing user engagement through adaptive ad sequencing.
\newblock {\em Marketing Science}, 42(5):910--933.

\bibitem[Rusmevichientong et~al., 2010]{rusmevichientong2010dynamic}
Rusmevichientong, P., Shen, Z.-J.~M., and Shmoys, D.~B. (2010).
\newblock Dynamic assortment optimization with a multinomial logit choice model
  and capacity constraint.
\newblock {\em Operations Research}, 58(6):1666--1680.

\bibitem[Sahni et~al., 2019]{sahni2019experimental}
Sahni, N.~S., Narayanan, S., and Kalyanam, K. (2019).
\newblock An experimental investigation of the effects of retargeted
  advertising: The role of frequency and timing.
\newblock {\em Journal of Marketing Research}, 56(3):401--418.

\bibitem[Song et~al., 2019]{song2019diversify}
Song, Y., Sahoo, N., and Ofek, E. (2019).
\newblock When and how to diversify: A multicategory utility model for
  personalized content recommendation.
\newblock {\em Management Science}, 65(8):3737--3757.

\bibitem[Talluri and van Ryzin, 2004]{talluri2004}
Talluri, K. and van Ryzin, G. (2004).
\newblock Revenue management under a general discrete choice model of consumer
  behavior.
\newblock {\em Management Science}, 50(1):15--33.

\bibitem[Todri et~al., 2020]{todri2020tradeoffs}
Todri, V., Ghose, A., and Singh, P.~V. (2020).
\newblock Trade-offs in online advertising: Advertising effectiveness and
  annoyance dynamics across the purchase funnel.
\newblock {\em Information Systems Research}, 31(1):102--125.

\bibitem[Train, 2009]{train2009discrete}
Train, K.~E. (2009).
\newblock {\em Discrete Choice Methods with Simulation}.
\newblock Cambridge University Press, Cambridge, 2nd edition.

\bibitem[Wang et~al., 2026]{wang2026assortment}
Wang, C., Chen, N., Gao, P., Wang, Y., and Zhao, S. (2026).
\newblock Assortment optimization for the multinomial logit model with repeated
  customer interactions.
\newblock {\em Management Science}.

\bibitem[Warlop et~al., 2018]{warlop2018fighting}
Warlop, R., Lazaric, A., and Mary, J. (2018).
\newblock Fighting boredom in recommender systems with linear reinforcement
  learning.
\newblock In {\em Advances in Neural Information Processing Systems},
  volume~31, pages 1764--1773.

\bibitem[Zhang et~al., 2021]{zhang2021dynamic}
Zhang, Y., Bi, X., Tang, N., and Qu, A. (2021).
\newblock Dynamic tensor recommender systems.
\newblock {\em Journal of Machine Learning Research}, 22(65):1--35.

\bibitem[Zurek and Chen, 2025]{zurek2025spanagnostic}
Zurek, M. and Chen, Y. (2025).
\newblock Span-agnostic optimal sample complexity and oracle inequalities for
  average-reward {RL}.
\newblock In {\em Proceedings of the 38th Conference on Learning Theory},
  volume 291 of {\em Proceedings of Machine Learning Research}, pages
  6156--6209. PMLR.

\end{thebibliography}

\end{document}